\def\arxivversion{}
\def\acceptedrevision{}

\documentclass[10pt,twocolumn,letterpaper]{article}

\usepackage[pagenumbers]{cvpr}      %

\newif\iftemporal
\temporalfalse

\newif\ifframes
\framesfalse

\newif\ifappendix
\appendixtrue

\newcommand{\genRes}[2]{\expandafter\newcommand\csname #1\endcsname{#2\xspace}}

\newcommand{\method}{Puget\xspace}

\newcommand{\targetmodel}{\ensuremath{\mathcal{B}}\xspace}
\newcommand{\teachermodel}{\ensuremath{\mathcal{R}}\xspace}
\definecolor{modelSc}{HTML}{4269d0}\definecolor{modelTc}{HTML}{efb118}\definecolor{modelPc}{HTML}{ff725c}
\newcommand{\modelbox}[2]{{\setlength{\fboxsep}{0.4pt}\colorbox{#1!25}{\kern-0.3pt\textsf{\footnotesize #2}\kern-0.3pt}}}
\newcommand{\modelS}{\modelbox{modelSc}{S}\xspace}
\newcommand{\modelT}{\modelbox{modelTc}{T}\xspace}
\newcommand{\modelP}{\modelbox{modelPc}{P}\xspace}

\usepackage[normalem]{ulem}
\newif\ifrevisionmarkup
\ifdefined\acceptedrevision\revisionmarkupfalse\else\revisionmarkuptrue\fi
\DeclareRobustCommand{\revpending}[1]{#1}
\DeclareRobustCommand{\revdel}[1]{\ifrevisionmarkup{\color{red}\let\cite\revdelcite\let\cref\revdelcref\sout{#1}}\fi}
\newcommand{\revdelcite}[1]{\mbox{\citeorig{#1}}}
\newcommand{\revdelcref}[1]{\mbox{\creforig{#1}}}
\AtBeginDocument{\let\citeorig\cite\let\creforig\cref}
\newsavebox{\revremovedbox}
\makeatletter
\long\def\revdelblock#1{\ifrevisionmarkup\par\noindent\begingroup
  \let\revdel\@firstofone\let\revpending\@firstofone
  \begin{lrbox}{\revremovedbox}\begin{minipage}{\linewidth}\color{red}#1\end{minipage}\end{lrbox}%
  \begin{tikzpicture}
  \node[inner sep=0pt,outer sep=0pt,anchor=south west] (removedtext) at (0,0) {\usebox{\revremovedbox}};
  \draw[red] (removedtext.south west) -- (removedtext.north east);
  \draw[red] (removedtext.north west) -- (removedtext.south east);
  \end{tikzpicture}\par\endgroup\fi}
\makeatother

\usepackage{colortbl}
\usepackage{pifont}
\newcommand{\correct}{\textcolor{green!55!black}{\ding{51}}}
\newcommand{\incorrect}{\textcolor{red!75!black}{\ding{55}}}

\definecolor{cvprblue}{rgb}{0.21,0.49,0.74}
\usepackage[pagebackref,breaklinks,colorlinks,allcolors=cvprblue]{hyperref}

\def\confName{CVPR}
\def\confYear{2027}

\usepackage{array}

\usepackage{cuted} %

\usepackage{currfile} %

\usepackage{caption} %
\usepackage{dsfont} %
\usepackage{tikz}
\usetikzlibrary{arrows.meta,fit,backgrounds,calc}
\AtEndPreamble{%
  \crefname{section}{\S}{\S\S}\Crefname{section}{\S}{\S\S}%
  \crefformat{section}{\S#2#1#3}\crefformat{subsection}{\S#2#1#3}\crefformat{subsubsection}{\S#2#1#3}%
  \Crefformat{section}{\S#2#1#3}\Crefformat{subsection}{\S#2#1#3}\Crefformat{subsubsection}{\S#2#1#3}%
  \crefrangeformat{section}{\S\S#3#1#4--#5#2#6}\crefrangeformat{subsection}{\S\S#3#1#4--#5#2#6}%
  \crefmultiformat{section}{\S\S#2#1#3}{ and~#2#1#3}{, #2#1#3}{, and~#2#1#3}%
  \crefmultiformat{subsection}{\S\S#2#1#3}{ and~#2#1#3}{, #2#1#3}{, and~#2#1#3}}

\ifdefined\arxivversion
  \newcommand{\para}[1]{\paragraph{#1}}
\else
  \newcommand{\para}[1]{\textbf{#1}}
\fi

\genRes{NVMME}{2{,}700} %
\genRes{DenseAccVMME}{73.54} %
\genRes{DenseTTFTVMME}{13.40} %
\genRes{FixAccVMME}{66.84} %
\genRes{FixTTFTVMME}{1.13} %
\genRes{NLVB}{1{,}337} %
\genRes{DenseAccLVB}{68.96} %
\genRes{DenseTTFTLVB}{15.24} %
\genRes{FixAccLVB}{62.15} %
\genRes{FixTTFTLVB}{1.27} %
\genRes{NMVB}{3{,}800} %
\genRes{DenseAccMVB}{68.47} %
\genRes{DenseTTFTMVB}{1.14} %
\genRes{FixAccMVB}{55.64} %
\genRes{FixTTFTMVB}{0.21} %
\genRes{NHLV}{268} %
\genRes{DenseAccHLV}{66.42} %
\genRes{DenseTTFTHLV}{32.48} %
\genRes{FixAccHLV}{69.03} %
\genRes{FixTTFTHLV}{4.13} %
\genRes{NQ}{8{,}105} %
\genRes{FixK}{0.1} %
\genRes{VistaPts}{9} %
\genRes{VistaDom}{9} %
\genRes{VistaSpeedLo}{1.70} %
\genRes{VistaSpeedHi}{2.49} %
\genRes{AGPts}{24} %
\genRes{AGDom}{24} %
\genRes{AGSpeedLo}{2.13} %
\genRes{AGSpeedHi}{3.52} %
\genRes{AGMVBPts}{8} %
\genRes{AGMVBDom}{0} %
\genRes{AGMVBBestAcc}{69.55} %
\genRes{AGMVBBestTTFT}{0.54} %
\genRes{AGMVBTimedN}{2{,}996} %
\genRes{AGMVBScoredN}{3{,}796} %
\genRes{AGPerBench}{8} %
\genRes{FixMVBBestAcc}{67.26} %
\genRes{HLVFixK}{0.2} %
\genRes{HLVFixAcc}{72.39} %
\genRes{HLVFixTTFT}{8.54} %
\genRes{HLVGain}{5.97} %
\genRes{HLVSpeedup}{3.80} %
\genRes{HLVBestK}{0.3} %
\genRes{HLVBestAcc}{73.13} %
\genRes{HLVBestGain}{6.72} %
\genRes{HLVBestSpeedup}{2.23} %
\genRes{KeepPairs}{6} %
\genRes{KeepPairsVista}{6} %
\genRes{KeepPairsSlower}{6} %
\genRes{DenseEncVMME}{2.66} %
\genRes{DenseEncLVB}{3.00} %
\genRes{DenseEncMVB}{0.421} %
\genRes{DenseEncHLV}{9.85} %
\genRes{FloorPts}{8} %
\genRes{FloorPtsAll}{20} %
\genRes{FloorK}{0.2} %
\genRes{FloorMarginLo}{0.14} %
\genRes{FloorMarginHi}{1.31} %
\genRes{FloorNearK}{0.3} %
\genRes{FloorNearMs}{56} %
\genRes{FloorCostLo}{4.34} %
\genRes{FloorCostHi}{12.83} %
\genRes{RevDomVista}{0} %
\genRes{RevDomAG}{0} %
\genRes{MarginPP}{1} %
\genRes{VistaDomMargin}{8} %
\genRes{VistaMarginSpeedLo}{1.27} %
\genRes{VistaMarginSpeedHi}{2.07} %
\genRes{AGDomMargin}{24} %
\genRes{VistaDomCons}{9} %
\genRes{VistaSpeedLoCons}{1.42} %
\genRes{AGDomCons}{24} %
\genRes{BlankShiftMax}{0.18} %
\genRes{CeilLo}{1.21} %
\genRes{CeilHi}{1.87} %
\genRes{TileCellsSq}{64} %
\genRes{CoarseSharePct}{15.6} %
\genRes{FineMaxPct}{8.44} %
\genRes{ScorerShareLo}{30} %
\genRes{ScorerShareHi}{37} %
\genRes{AGResidMaxMs}{7.5} %
\genRes{AGResidMaxPct}{0.9} %
\genRes{AGPubGapVMMELo}{2.70} %
\genRes{AGPubGapVMMEHi}{3.59} %
\genRes{AGPubGapLVBLo}{1.57} %
\genRes{AGPubGapLVBHi}{2.29} %
\genRes{AGPubGapMVBLo}{0.15} %
\genRes{AGPubGapMVBHi}{1.34} %
\genRes{AGPubGapHLVLo}{4.09} %
\genRes{AGPubGapHLVHi}{6.70} %
\genRes{AGPubDom}{24} %
\genRes{AGPubSpeedLo}{1.41} %
\genRes{AGPubGapLo}{1.57} %
\genRes{AGPubGapHi}{6.70} %
\genRes{HLVGapQ}{7} %
\genRes{HLVOneQ}{0.37} %
\genRes{HWVMME}{1.8} %
\genRes{HWLVB}{2.6} %
\genRes{HWMVB}{1.6} %
\genRes{HWHLV}{5.7} %
\genRes{DiffHWLo}{2.1} %
\genRes{DiffHWHi}{3.6} %
\genRes{VistaMatchSig}{0} %
\genRes{MatchMarginHi}{1.78} %
\genRes{VistaDomSig}{2} %
\genRes{VistaSigSpeedLo}{1.21} %
\genRes{VistaSigSpeedHi}{1.64} %
\genRes{LatGainLo}{0.87} %
\genRes{LatGainHi}{3.97} %
\genRes{LatGainSig}{2} %
\genRes{HLVSpeedLo}{1.15} %
\genRes{HLVSpeedHi}{7.87} %
\genRes{HLVSigN}{0} %
\genRes{HLVDiffHW}{7.8} %
\genRes{HLVGainQ}{16} %
\genRes{HLVBestGainQ}{18} %
\genRes{AGSpanMax}{2.61} %
\genRes{CoarseCellPct}{1.56} %
\genRes{KeepPairsVistaAdj}{6} %
\genRes{KeepPairsSig}{2} %
\genRes{FramesVMME}{344} %
\genRes{HostTokVMME}{137{,}157} %
\genRes{FramesLVB}{351} %
\genRes{HostTokLVB}{153{,}029} %
\genRes{FramesMVB}{63} %
\genRes{HostTokMVB}{17{,}722} %
\genRes{FramesHLV}{292} %
\genRes{HostTokHLV}{505{,}813} %
\genRes{StretchLo}{8} %
\genRes{StretchHi}{29} %
\genRes{ScorerGFLOPsTile}{12.2} %
\genRes{CrossNoiseMs}{100} %
\genRes{FixCostLo}{6.70} %
\genRes{FixCostHi}{12.83} %
\genRes{CopyFloorKOneMs}{118} %
\genRes{CopyFloorKTwoMs}{49} %
\genRes{FloorMarginOtherLo}{0.74} %
\genRes{ScorerShareCopyMVB}{52} %
\genRes{VistaCopySpeedLo}{1.45} %
\genRes{VistaCopySpeedHi}{1.69} %
\genRes{ScorerSecLo}{0.07} %
\genRes{ScorerSecHi}{1.24} %
\genRes{VistaNonInfLo}{0.38} %
\genRes{VistaNonInfHi}{3.48} %
\genRes{HLVNonInfKOne}{5.31} %
\genRes{HLVNonInfLo}{1.04} %
\genRes{HLVNonInfHi}{1.82} %
\genRes{HLVStep}{3.36} %
\genRes{AGMVBSigN}{3} %
\genRes{FreeSelDom}{8} %
\genRes{FreeSelSpeedLo}{1.23} %
\genRes{FreeSelSpeedHi}{1.69} %
\genRes{FreeSelLoVMME}{3.23} %
\genRes{FreeSelHiVMME}{3.80} %
\genRes{FreeSelCopyLoMs}{\ensuremath{-}1} %
\genRes{FreeSelCopyHiMs}{70} %
\genRes{AGFreeDom}{19} %
\genRes{AGFreeSpeedLo}{1.09} %
\genRes{AGFreeSpeedHi}{1.79} %
\genRes{AGFreeUndom}{5} %
\genRes{AGFreeAccGapLo}{20.90} %
\genRes{AGFreeAccGapHi}{23.13} %
\genRes{AGGazeShareMin}{67} %
\genRes{BreakEvenFix}{11.8} %
\genRes{BreakEvenBest}{3.4} %
\genRes{BestKVMME}{0.4} %
\genRes{PrefillDiffLoMs}{8} %
\genRes{PrefillDiffHiMs}{38} %
\genRes{PrefillDiffHiPct}{9.2} %
\genRes{DenseTTFTMVBFine}{1.139} %
\genRes{FixTTFTMVBFine}{0.214} %
\genRes{FloorKOneMarginLo}{1.53} %
\genRes{FloorKOneMarginHi}{5.72} %
\genRes{CopyEstVMME}{0.69} %
\genRes{CopyEstLVB}{0.77} %
\genRes{CopyEstHLV}{2.54} %
\genRes{CopySpeedVistaLo}{1.41} %
\genRes{CopySpeedVistaHi}{1.83} %
\genRes{CopySpeedAGLo}{1.32} %
\genRes{CopySpeedAGHi}{2.18} %
\genRes{FreeSelCopyDom}{4} %
\genRes{FreeSelCopySpeedLo}{1.07} %
\genRes{FreeSelCopySpeedHi}{1.25} %
\genRes{AGFreeCopyDom}{3} %
\genRes{FloorKOneCopyMarginLo}{0.83} %
\genRes{FloorKOneCopyMarginHi}{3.17} %
\genRes{HLVCopySpeedLo}{1.06} %
\genRes{HLVCopySpeedHi}{4.87} %
\genRes{BreakEvenFixCopy}{7.3} %
\genRes{BreakEvenBestCopy}{2.8} %
\genRes{ScorerShareCopyLo}{52} %
\genRes{ScorerShareCopyHi}{60} %
\genRes{ScorerEncPctLo}{13} %
\genRes{ScorerEncPctHi}{16} %
\genRes{VistaNonInfSimLo}{1.28} %
\genRes{VistaNonInfSimHi}{4.99} %
\genRes{CacheEncBreakLo}{1.2} %
\genRes{CacheEncBreakHi}{1.9} %
\genRes{CapCrossDom}{7} %
\genRes{CapCrossPts}{15} %
\genRes{CapDenseAccVMME}{72.22} %
\genRes{CapDenseTTFTVMME}{5.69} %
\genRes{CapPts}{18} %
\genRes{CapDom}{18} %
\genRes{CapSpeedLo}{1.39} %
\genRes{CapSpeedHi}{6.97} %
\genRes{CapVistaGapHLVLo}{6.35} %
\genRes{CapVistaGapHLVHi}{12.69} %
\genRes{CapVistaGapOtherHi}{5.66} %
\genRes{CoarseMVBQ}{4{,}000} %
\genRes{PoseQ}{200} %
\genRes{CoarseAblVMME}{5.59} %
\genRes{CoarseAblLVB}{3.07} %
\genRes{CoarseAblMVB}{2.45} %
\genRes{CoarseAblHLV}{0.74} %
\genRes{StageScorerVMME}{0.41} %
\genRes{StageEncLoVMME}{0.20} %
\genRes{StageEncHiVMME}{1.13} %
\genRes{StagePrefillLoVMME}{0.52} %
\genRes{StagePrefillHiVMME}{3.65} %
\genRes{StageVistaLoVMME}{4.00} %
\genRes{StageVistaHiVMME}{4.02} %
\genRes{StageAGLoVMME}{1.39} %
\genRes{StageAGHiVMME}{1.90} %
\genRes{NMVBTasks}{19} %
\genRes{RandGain}{4.86} %
\genRes{RandGainPM}{1.80} %
\genRes{RandN}{1{,}976} %
\genRes{RLDelta}{0.13} %
\genRes{RLCILo}{\ensuremath{-}0.26} %
\genRes{RLCIHi}{0.51} %
\genRes{RLDeltaVMME}{0.86} %
\genRes{RLCILoVMME}{0.25} %
\genRes{RLCIHiVMME}{1.47} %
\genRes{GateGainMVB}{1.22} %
\genRes{ScoutGain}{4.26} %
\genRes{ScoutGainCoarse}{2.63} %
\genRes{ScoutMsOurs}{85} %
\genRes{ScoutMsVista}{191} %
\genRes{ScoutRatio}{2.25} %
\genRes{DPOPairPct}{7.60} %
\genRes{DPOGatePct}{50} %
\genRes{ContamQ}{11} %
\genRes{ContamPct}{0.29} %
\genRes{ContamShift}{0.14} %
\genRes{FrameCap}{512} %
\genRes{CapFrames}{256} %
\genRes{CoarseM}{2} %
\genRes{HLVDenseFrames}{138} %
\genRes{HLVDenseFramesHD}{244} %
\genRes{ClampN}{216} %
\genRes{ClampKeep}{0.47} %
\genRes{DesignVMMEQ}{256} %
\genRes{DesignCoarseGain}{0.77} %
\genRes{DesignTileGain}{\ensuremath{-}0.27} %
\genRes{HardDevN}{900} %
\genRes{HardDevPer}{256} %
\genRes{HardDevHLV}{132} %
\genRes{SampleFPS}{1} %
\genRes{FrameFloor}{64} %
\genRes{NVILADivisor}{16} %
\genRes{HLVSrcW}{2{,}560} %
\genRes{HLVSrcH}{1{,}440} %
\genRes{KeepMin}{0.1} %
\genRes{KeepMax}{0.5} %
\genRes{KeepStep}{0.1} %
\genRes{VistaRLo}{0.10} %
\genRes{VistaRMid}{0.15} %
\genRes{VistaRHi}{0.20} %
\genRes{PatchPx}{16} %
\genRes{CellPx}{32} %
\genRes{MergeSide}{2} %
\genRes{TilePx}{256} %
\genRes{TileCells}{8} %
\genRes{VisLayers}{8} %
\genRes{VisLayersAll}{12} %
\genRes{ScorerWidth}{768} %
\genRes{QFLayers}{8} %
\genRes{NumQueries}{16} %
\genRes{TextWindow}{64} %
\genRes{LabelCoverPct}{25} %
\genRes{CILevel}{95} %
\genRes{ScoutFrames}{64} %
\genRes{ScoutKeepPct}{10} %
\genRes{ScoutConvergePct}{30} %
\genRes{ScoutConvergeGap}{0.77} %
\genRes{DenseBiasPct}{0.8} %
\genRes{TimerNoiseMs}{50} %
\genRes{BlankPct}{0.03} %
\genRes{VistaOOMGiB}{1.10} %
\genRes{GateGainVMME}{0.20} %
\genRes{GateGainLVB}{\ensuremath{-}0.78} %
\genRes{GateGainHLV}{\ensuremath{-}0.16} %
\genRes{DiscordLo}{8.25} %
\genRes{DiscordHi}{11.34} %
\genRes{AGPubVMME}{67.0} %
\genRes{AGPubLVB}{61.0} %
\genRes{AGPubMVB}{69.7} %
\genRes{AGPubHLV}{52.6} %
\genRes{TempQueries}{16} %
\genRes{TempKFloorPct}{88.75} %
\genRes{TempNecCtxPct}{24.6} %
\genRes{TempNecLocPct}{49.2} %
\genRes{TGatePooledPP}{1.0} %
\genRes{TGateLVBPP}{2.0} %
\genRes{TGateOraclePP}{1} %
\genRes{TGateOracleSavePct}{20} %
\genRes{TGateKMax}{0.3} %
\genRes{RLDeltaLVB}{\ensuremath{-}0.89} %
\genRes{RLCILoLVB}{\ensuremath{-}1.94} %
\genRes{RLCIHiLVB}{0.14} %
\genRes{RLDeltaHLV}{0.07} %
\genRes{RLCILoHLV}{\ensuremath{-}2.16} %
\genRes{RLCIHiHLV}{2.31} %
\genRes{RLDeltaMVB}{\ensuremath{-}0.03} %
\genRes{RLCILoMVB}{\ensuremath{-}0.64} %
\genRes{RLCIHiMVB}{0.57} %
\genRes{DiscordVMME}{8.25} %
\genRes{DiscordLVB}{10.63} %
\genRes{DiscordHLV}{9.03} %
\genRes{DiscordMVB}{11.34} %
\genRes{PreGateGainMVB}{\ensuremath{-}0.23} %
\genRes{PreGateGainVMME}{\ensuremath{-}0.41} %
\genRes{PreGateGainLVB}{\ensuremath{-}0.78} %
\genRes{PreGateGainHLV}{\ensuremath{-}3.42} %
\genRes{DPOPairN}{63} %
\genRes{DPOPairTotal}{829} %
\genRes{DPOBandPass}{2} %
\genRes{DPOBandN}{4} %
\genRes{DPOBandReq}{3} %
\genRes{DPOBestLoss}{0.8247} %
\genRes{DPOBestEpoch}{2} %
\genRes{DPOThrBetter}{6} %
\genRes{DPOThrTied}{3} %
\genRes{DPOThrWorse}{11} %
\genRes{DPOTokLo}{5} %
\genRes{DPOTokHi}{59} %
\genRes{VistaPortAcc}{67.53} %
\genRes{VistaPortDense}{68.39} %
\genRes{VistaPortRetPct}{25} %
\genRes{PortFrames}{64} %
\genRes{PortGeoms}{5} %
\genRes{PortSelections}{40} %
\genRes{AGTlrA}{0.6} %
\genRes{AGTlrB}{0.7} %
\genRes{AGTlrC}{1.4} %
\genRes{AGTlrD}{2.8} %
\genRes{AGShortClips}{4} %
\genRes{RLGroup}{8} %
\genRes{RLTrainVideos}{896} %
\genRes{RLValVideos}{128} %
\genRes{RLValQ}{536} %
\genRes{JacN}{8} %
\genRes{JacLo}{0.03} %
\genRes{JacHi}{0.52} %
\genRes{JacMean}{0.28} %
\genRes{ContextLimit}{262{,}144} %
\genRes{ContextFracPct}{95} %
\genRes{ContextBudget}{249{,}036} %
\genRes{AGHtoDMs}{0.2573} %
\genRes{AGHtoDN}{21} %
\genRes{AGHtoDResidPct}{1.17} %
\genRes{RLBootN}{4{,}000} %
\genRes{PugetTileUploadMs}{89} %
\genRes{VistaScoutUploadMs}{12} %
\genRes{VistaSerialResidMs}{0.4} %
\genRes{NumSlices}{16} %
\genRes{RandSlices}{8} %
\genRes{DPOInitLoss}{0.693} %
\genRes{AGNegBandLo}{18} %
\genRes{AGNegBandHi}{37} %
\genRes{HLVHDW}{1{,}920} %
\genRes{HLVHDH}{1{,}088} %
\genRes{CoarseRLPtsZero}{12} %
\genRes{CoarseRLPtsTwo}{10} %
\genRes{CoarseRLDomZeroVMME}{5} %
\genRes{CoarseRLDomTwoVMME}{1} %
\genRes{CoarseRLDomZeroLVB}{5} %
\genRes{CoarseRLDomTwoLVB}{3} %
\genRes{CoarseRLDomZeroMVB}{0} %
\genRes{CoarseRLDomTwoMVB}{5} %
\genRes{CoarseRLDomZeroHLV}{1} %
\genRes{CoarseRLDomTwoHLV}{5} %
\genRes{ScoutCoarseAccMax}{1.00} %
\genRes{ScoutCoarseMsLo}{4.2} %
\genRes{ScoutCoarseMsHi}{14.3} %
\genRes{ScoutCoarseTok}{355} %
\genRes{QCEmptyGain}{1.2} %
\genRes{QCGenericGain}{2.0} %
\genRes{QCCells}{42} %
\genRes{QCEmptyWins}{25} %
\genRes{QCCellQ}{128} %
\genRes{PreTrainN}{500{,}000} %
\genRes{PreValN}{50{,}000} %
\genRes{PreCats}{1{,}283} %
\genRes{PreCatsCOCO}{80} %
\genRes{PreCatsLVIS}{1{,}203} %
\genRes{PreNegPct}{30} %
\genRes{PreGenMin}{2} %
\genRes{ScorerAP}{0.787} %
\genRes{CosineAP}{0.515} %
\genRes{RandomAP}{0.19} %
\genRes{QFHeadParamsLo}{77} %
\genRes{QFHeadParamsHi}{255} %
\genRes{LineageAccVMME}{59.93} %
\genRes{LineageAccLVB}{55.27} %
\genRes{MuseN}{20{,}000} %
\genRes{MuseNVPct}{11.5} %
\genRes{MuseSOPct}{43.8} %
\genRes{MuseRejPct}{28.7} %
\genRes{MuseDropPct}{16.0} %
\genRes{MuseExhaustPct}{89.7} %
\genRes{MuseVotes}{3} %
\genRes{MuseVotePass}{2} %
\genRes{MuseCands}{5} %
\genRes{MuseCapSec}{12} %
\genRes{MuseCapPct}{80} %
\genRes{MuseCapRanges}{5} %
\genRes{TempCtxN}{48{,}159} %
\genRes{TempNecN}{15{,}356} %
\genRes{TempSufN}{16{,}114} %
\genRes{TempVFourPts}{24} %
\genRes{TempVFourLVBAcc}{56.25} %
\genRes{TempVFourLVBTok}{18{,}284} %
\genRes{TempInitLVBAcc}{50.39} %
\genRes{TempInitLVBTok}{9{,}011} %
\genRes{DPOSlots}{16} %
\genRes{DPOTopK}{7} %
\genRes{DPOTopKLo}{10} %
\genRes{DPOTopKHi}{70} %
\genRes{DPOBern}{8} %
\genRes{DPOPairCap}{120} %
\genRes{DPOBeta}{0.1} %
\genRes{DPOEpochs}{20} %
\genRes{DPOScoutCtx}{48} %
\genRes{DPOScoutEvals}{768} %
\genRes{DPOScoutGPUh}{0.36} %
\genRes{DPOScoutMixed}{10} %
\genRes{DPOScoutCoI}{13.09} %
\genRes{DPOScoutCoIDC}{10.14} %
\genRes{DPORosterCtx}{214{,}630} %
\genRes{DPORosterVid}{53{,}102} %
\genRes{DPOCostOnlyPct}{93.4} %
\genRes{DPOCoIPct}{6.6} %
\genRes{DPOParetoPct}{41.7} %
\genRes{DPODenseCorrectPct}{88.7} %
\genRes{DPOPrefAcc}{0.874} %
\genRes{TDPOInitLoss}{0.5372} %
\genRes{TDPOOneLoss}{21.47} %
\genRes{TDPOEveryLoss}{18.74} %
\genRes{DPOThrPts}{20} %
\genRes{VMMEVideos}{900} %
\genRes{VMMEQPerVid}{3} %
\genRes{AGParamsM}{3.26} %
\genRes{AGPaperMs}{193} %
\genRes{AGReproCapMs}{150.9} %
\genRes{AGReproFreeMs}{300.9} %
\genRes{AGSelRatioLo}{3.30} %
\genRes{AGSelRatioHi}{6.42} %
\genRes{AGSelCopyRatioLo}{1.24} %
\genRes{AGSelCopyRatioHi}{2.11} %
\genRes{AGPubCopyDom}{24} %
\genRes{AGPubCopySpeedLo}{1.04} %
\genRes{RLEpochs}{20} %
\genRes{DPOLabeledCtx}{194{,}604} %
\genRes{DPOThrSignP}{0.33} %
\genRes{ScorerCompileX}{1.50} %
\genRes{BriefPivotPP}{1} %
\genRes{ScorerEncCopyPctLo}{37} %
\genRes{ScorerEncCopyPctHi}{41} %
\genRes{PlaceSaveKOneVMME}{1.36} %
\genRes{PlaceSaveKFiveVMME}{0.43} %
\genRes{PlaceSharePct}{12} %
\genRes{FixSpeedCopyMVB}{3.7} %
\genRes{ScoutCopyRatio}{1.16} %
\genRes{VistaMatchKLo}{0.2} %
\genRes{VistaMatchKHi}{0.4} %
\genRes{QFreeCacheX}{1.9} %
\genRes{MuseGuessPassLo}{10} %
\genRes{MuseGuessPassHi}{16} %
\genRes{DPOCallRatio}{10} %
\genRes{PostEncXKOneLo}{1.69} %
\genRes{PostEncXKOneHi}{1.75} %
\genRes{PostEncXKFiveLo}{1.07} %
\genRes{PostEncXKFiveHi}{1.13} %
\genRes{PostEncVitPctLo}{82} %
\genRes{PostEncVitPctHi}{84} %
\genRes{QCSignP}{0.28} %
\genRes{MuseGuessNecLo}{84} %
\genRes{MuseGuessNecHi}{90} %
\genRes{TextTowerParamsM}{449.7} %
\genRes{DPOCallsM}{3.1} %
\genRes{RandAffKMVB}{0.3} %
\genRes{RandAffKVL}{0.2} %
\genRes{RandAffGainMVB}{9.43} %
\genRes{RandAffGainLo}{2.03} %
\genRes{RandAffGainHi}{2.47} %
\genRes{RelDomFreeSel}{2} %
\genRes{RelDomAGFree}{1} %
\genRes{RelDomAGPub}{22} %
\genRes{RLDomFix}{3} %
\genRes{RandTieGainMVB}{6.14} %
\genRes{TempQPctMVB}{29} %
\genRes{TempQPctVMME}{29} %
\genRes{TempQPctLVB}{68} %
\genRes{EventRelPctMVB}{20} %
\genRes{EventRelPctVMME}{21} %
\genRes{EventRelPctLVB}{67} %
\genRes{RelSegPctMVB}{8.3} %
\genRes{RelSegPctVMME}{7.4} %
\genRes{RelSegPctLVB}{0.9} %
\genRes{TempPairsN}{62{,}940} %
\genRes{TTFTEstImageQA}{88} %
\genRes{TTFTEstTextQA}{58} %
\genRes{TTFTEstRatioImageQA}{150} %
\genRes{TTFTEstRatioTextQA}{230} %
\genRes{VerTorch}{2.8.0} %
\genRes{VerCuda}{12.8} %
\genRes{VerTransformers}{5.10.1} %
\genRes{VerFlashAttn}{2.8.3} %
\genRes{VerAGTorch}{2.6} %
\genRes{VerAGCuda}{12.4} %
\genRes{HeadK}{.1} %
\genRes{QwenTTFTVMME}{13.40} %
\genRes{QwenEncVMME}{2.66} %
\genRes{QwenTTFTHLV}{32.48} %
\genRes{QwenEncHLV}{9.85} %
\genRes{PugetTTFTVMME}{1.24} %
\genRes{PugetSpeedVMME}{10.8} %
\genRes{PugetCostLo}{6.1} %
\genRes{PugetCostHi}{10.1} %
\genRes{PugetHLVGain}{1.1} %
\genRes{PugetHLVSpeed}{6.2} %
\genRes{VistaTotal}{24} %
\genRes{VistaMatched}{20} %
\genRes{VistaUnmatched}{4} %
\genRes{VistaMatchSpeedLo}{1.01} %
\genRes{VistaMatchSpeedHi}{7.3} %
\genRes{VistaLatGainHi}{9.7} %
\genRes{AutoGazeTotal}{11} %
\genRes{AutoGazeMatched}{9} %
\genRes{AutoGazeUnmatched}{2} %
\genRes{AutoGazeT}{.6} %
\genRes{AutoGazeUnmatchedGap}{.3} %
\genRes{AutoGazeHLVGap}{6.7} %
\genRes{AutoGazeMatchSpeedLo}{1.21} %
\genRes{AutoGazeMatchSpeedHi}{2.8} %
\genRes{PriorMatchSpeedHi}{7.3} %
\genRes{PrunerShareLo}{31} %
\genRes{PrunerShareHi}{36} %
\genRes{BdQwenPrefillVMME}{10.67} %
\genRes{BdQwenVisVMME}{2.66} %
\genRes{BdPugetVisVMMELo}{.15} %
\genRes{BdPugetVisVMMEHi}{2.38} %
\genRes{BdPugetPrefillVMMELo}{.35} %
\genRes{BdPugetPrefillVMMEHi}{9.28} %
\genRes{BdPrunerMVB}{.09} %
\genRes{BdPrunerHLV}{1.71} %
\genRes{BdVistaFloorMVB}{.76} %
\genRes{BdVistaFloorHLV}{27.66} %
\genRes{BdVistaFloorK}{.4} %
\genRes{BdVistaKLow}{.1} %
\genRes{BdVistaFloorShare}{89} %
\genRes{BdAGGazeDropLo}{1.8} %
\genRes{BdAGGazeDropHi}{7.5} %
\genRes{BdQwenHLVKeptPct}{50} %
\genRes{BdQwenPTTFT}{101.1} %
\genRes{BdQwenPFitErr}{.6} %
\genRes{BdAGGazeVisMin}{67} %
\genRes{PugetSpeedKLo}{5.2} %
\genRes{PugetSpeedKHi}{11.1} %
\genRes{PugetDropOne}{1} %
\genRes{PugetDropTwo}{2} %
\genRes{PugetDropFour}{4} %
\genRes{PugetSpeedDropOne}{2.0} %
\genRes{PugetSpeedDropTwoLo}{2.4} %
\genRes{PugetSpeedDropTwoHi}{4.5} %
\genRes{PugetSpeedDropFourLo}{3.0} %
\genRes{PugetSpeedDropFourHi}{6.7} %
\genRes{PugetMVBK}{.6} %
\genRes{PugetMVBSpeed}{1.6} %
\genRes{ContextTokens}{262{,}144} %
\genRes{HLVRes}{1440} %
\genRes{HLVMinTokens}{306{,}000} %
\genRes{HLVFrames}{298} %
\genRes{QwenHLVFrames}{138} %
\genRes{PugetHLVOverPct}{0} %
\genRes{VistaEdgeKLVB}{.6} %
\genRes{VistaEdgeKVMME}{.8} %
\genRes{VistaEdgeSpeedLVB}{2.0} %
\genRes{VistaEdgeSpeedVMME}{1.3} %
\genRes{VistaGapLVB}{.8} %
\genRes{VistaGapVMME}{.5} %
\genRes{VistaHLVKMin}{.1} %
\genRes{VistaHLVKMax}{.4} %
\genRes{AutoGazeTLow}{.3} %
\genRes{AutoGazeTHigh}{4.8} %
\genRes{AGNSpeedLo}{1.3} %
\genRes{AGNSpeedHi}{2.4} %
\genRes{AGAVMMESpeed}{2.8} %
\genRes{AGALVBGain}{.2} %
\genRes{AGALVBSpeed}{1.2} %
\genRes{VistaFastKVista}{.3} %
\genRes{VistaFastKPuget}{.1} %
\genRes{PugetMVBBestK}{.7} %
\genRes{AGAHLVSpeed}{1.7} %
\genRes{TrainQN}{118{,}255} %
\genRes{TrainAcceptedN}{49{,}704} %
\genRes{TrainAcceptedLLaVAN}{38{,}940} %
\genRes{TrainAcceptedVMN}{10{,}764} %
\genRes{TrainSkippedN}{43{,}084} %
\genRes{TrainDroppedN}{24{,}177} %
\genRes{TrainRejectedN}{1{,}286} %
\genRes{TrainAmbiguousN}{4} %
\genRes{TrainLLaVAQN}{88{,}308} %
\genRes{TrainVMQN}{29{,}947} %
\genRes{TrainLLaVAMaxMin}{3} %
\genRes{TrainVMMaxMin}{75} %
\genRes{TempTrainN}{74{,}798} %
\genRes{TempValN}{4{,}475} %
\genRes{TempTrainRoundedN}{75k} %
\genRes{TempValRoundedN}{4.5k} %
\genRes{TempValTemporalN}{3{,}867} %
\genRes{TempValReplayN}{608} %
\genRes{PrefTrainN}{72{,}301} %
\genRes{PrefValN}{4{,}240} %
\genRes{PrefTrainRoundedN}{72k} %
\genRes{PrefValRoundedN}{4.2k} %
\genRes{PrefValTemporalN}{3{,}636} %
\genRes{PrefValReplayN}{604} %
\genRes{SegPosW}{12.6} %
\genRes{SampleMinFrames}{64} %
\genRes{SampleMaxFrames}{512} %
\genRes{TempPosW}{.49} %
\genRes{PrefSpatialPosW}{6.46} %
\genRes{PrefTemporalPosW}{.42} %
\genRes{AblKMin}{.1} %
\genRes{AblKMax}{.4} %
\genRes{AblTempGainLo}{.11} %
\genRes{AblTempGainHi}{.38} %
\genRes{AblTempLossHLV}{.28} %
\genRes{AblPrefGainLo}{.20} %
\genRes{AblPrefGainHi}{.64} %
\genRes{AblPrefGainHLV}{2.15} %
\genRes{AblCILevel}{95} %
\genRes{AblPoolTemp}{.25} %
\genRes{AblPoolTempCI}{.19} %
\genRes{AblPoolTempTemporal}{.36} %
\genRes{AblPoolFull}{.61} %
\genRes{AblPoolFullCI}{.32} %
\genRes{AblPoolFullTemporal}{.89} %
\genRes{AblPoolFullTemporalCI}{.60} %
\genRes{ThumbGainLVB}{6.2} %
\genRes{ThumbGainVMME}{5.7} %
\genRes{ThumbGainMVB}{2.5} %
\genRes{ThumbTokensLVB}{2{,}616} %
\genRes{ThumbTokensVMME}{2{,}388} %
\genRes{ThumbTokensMVB}{401} %
\genRes{InfLow}{.01} %
\genRes{InfSpatialLowStageOne}{89} %
\genRes{InfSpatialLowStageThree}{10} %
\genRes{InfSpatialStdStageOne}{4.3} %
\genRes{InfSpatialStdStageThree}{1.4} %
\genRes{InfTemporalStdStageTwo}{.04} %
\genRes{InfTemporalStdStageThree}{.04} %
\genRes{InfChangedTemporalStageTwo}{3.7} %
\genRes{InfChangedOtherStageTwo}{1.2} %
\genRes{InfChangedTemporalStageThree}{13.7} %
\genRes{InfChangedOtherStageThree}{5.5} %
\genRes{InfChangedSegStageTwo}{7.1} %
\genRes{InfChangedSegStageThree}{17.0} %
\genRes{InfChangedEventStageTwo}{2.9} %
\genRes{InfChangedEventStageThree}{12.9} %
\genRes{InfChangedNonTemporalStageTwo}{.9} %
\genRes{InfChangedNonTemporalStageThree}{4.7} %
\genRes{InfChangedRatio}{3.7} %
\genRes{InfDoseLo}{2} %
\genRes{InfDoseHi}{10} %
\genRes{InfDoseHighShare}{8} %
\genRes{InfDoseHighGain}{2.69} %
\genRes{InfDoseHighCI}{1.89} %
\genRes{InfDoseLowGain}{.17} %
\genRes{InfDoseLowCI}{.43} %
\genRes{InfFramesSpatialLVB}{99} %
\genRes{InfFramesLVB}{81} %
\genRes{InfFramesSpatialVMME}{100} %
\genRes{InfFramesVMME}{88} %
\genRes{InfFramesLVBStageTwo}{93} %
\genRes{InfFramesVMMEStageTwo}{96} %
\genRes{InfSegN}{528} %
\genRes{InfSegMiddleN}{20} %
\genRes{InfSegMiddleAuc}{.41} %
\genRes{InfSegAucStageTwo}{1.00} %
\genRes{InfSegAucHighStageTwo}{77} %
\genRes{InfSegAucStageThree}{.98} %
\genRes{InfSegAucHighStageThree}{64} %
\genRes{InfSegAucCut}{.9} %
\genRes{InfHalfStageOne}{50} %
\genRes{InfHalfStageTwo}{57} %
\genRes{InfHalfStageThree}{64} %
\genRes{InfHalfStageTwoLow}{58} %
\genRes{InfHalfStageThreeLow}{68} %
\genRes{InfSegPInStageTwo}{.60} %
\genRes{InfSegPOutStageTwo}{.33} %
\genRes{InfSegPInStageThree}{.73} %
\genRes{InfSegPOutStageThree}{.49} %
\genRes{InfSegKeepInStageTwo}{12} %
\genRes{InfSegKeepOutStageTwo}{8} %
\genRes{InfSegKeepInStageThree}{14} %
\genRes{InfSegKeepOutStageThree}{6} %
\genRes{InfSegFramesStageTwo}{96} %
\genRes{InfSegFramesStageThree}{78} %
\genRes{QualHalfStageOne}{55} %
\genRes{QualHalfStageTwo}{86} %
\genRes{QualHalfStageThree}{98} %
\genRes{QualHalfRestStageTwo}{14} %
\genRes{QualFramesStageTwo}{97} %
\genRes{QualFramesStageThree}{53} %
\genRes{QualPFirstMin}{.70} %
\genRes{QualPFirstMax}{.94} %
\genRes{QualPSecondMax}{.16} %
\genRes{InfHLVTemporal}{.99} %
\genRes{SweepKLow}{.05} %
\genRes{SweepKFrom}{.1} %
\genRes{SweepKTo}{.9} %
\genRes{SweepKStep}{.1} %
\genRes{SweepKToHLV}{.4} %
\genRes{QualKSame}{.1} %
\genRes{QualRunnerFrame}{7/64} %
\genRes{QualFrameTimes}{4.4, 11.8, 25.8, 31.0, 34.0, and 35.4} %
\genRes{QualRopeFrame}{43/64} %
\genRes{QualKStageOne}{.45} %
\genRes{QualKStageTwo}{.25} %
\genRes{QualKStageThree}{.1} %
\genRes{LabelCovLLaVA}{50} %
\genRes{LabelCovVM}{9} %
\genRes{LabelDurLLaVA}{59} %
\genRes{LabelDurVM}{18} %
\genRes{LabelHalfPct}{25} %
\genRes{PatchGamma}{.25} %

\newcommand{\papertitle}{Puget: A Spatiotemporal-Relevance Patch Pruner for
High-Throughput
Video LLMs}
\title{\papertitle}

\newcommand{\berkeleyAuthor}{$^{1}$}
\newcommand{\metaAuthor}{$^{2}$}

\author{
Chanwut Kittivorawong\berkeleyAuthor\quad
Litao Hu\metaAuthor\quad
Zhaoning Yu\metaAuthor\quad
Ruixue Lian\metaAuthor\quad
Xuewen Zhang\metaAuthor\\
Xiaohui Chen\metaAuthor\quad
Hao Wang\metaAuthor\quad
Zihao Wang\metaAuthor\quad
Aashu Singh\metaAuthor\quad
Fujun Liu\metaAuthor\quad
Alvin Cheung\berkeleyAuthor \\
\berkeleyAuthor University of California, Berkeley\quad
\metaAuthor Meta\\
{\tt\small chanwutk@berkeley.edu, \{litaohu, zhaoning, rxlian, xuewenzhang, xchen16,}\\
{\tt\small wangh, zihaowang1, fujunliu, aashusingh\}@meta.com, akcheung@cs.berkeley.edu}
}

\begin{document}
\maketitle
\begin{abstract}
Video LLMs answer questions about a video by encoding patches from its frames into visual tokens,
but a video produces so many patches that serving these models at high throughput is expensive.
Prior pruners reduce the number of patches by removing redundancy without considering the question, or by selecting frames and patches separately.
In video question answering,
background regions and events unrelated to the question are unnecessary,
so their patches can be pruned.
A patch is needed only when it shows a relevant region during a relevant event,
so its spatial and temporal relevance should be decided together.
We present \method{},
an efficient patch pruner that considers both the spatial and the temporal relevance of each patch to the question.
Spatially,
\method{} discards patches that are visually irrelevant to the question.
Temporally,
it discards patches from events unrelated to the question,
\eg, the end of the video when the question asks about its beginning.
Instead of relying only on heuristics or proxy objectives,
\method{} learns its pruning preference from the video LLM it prunes for.
We train \method{} in three steps,
with spatial pretraining on image segmentation datasets turned into questions by prompt templates,
temporal pretraining on video QA datasets with temporal labels distilled from a large reasoning model,
and preference fine-tuning on spatial and temporal labels verified by the target video LLM.
On 4 video QA benchmarks with Qwen3.5-9B,
\method{} matches the accuracy of prior pruners
with up to \PriorMatchSpeedHi{}$\times$ lower post-upload time to first token,
and it improves accuracy by up to \VistaLatGainHi{} points over Vista-LLM at matched time to first token.
\end{abstract}

\section{Introduction}
\label{sec:intro}

Video LLMs answer questions about a video by splitting its frames into patches,
encoding the patches with a vision encoder,
and passing the resulting visual tokens to an LLM.
Both steps are expensive,
because the vision encoder runs on every patch,
and the LLM prefill grows with the number of visual tokens.
On Qwen3.5-9B,
a VideoMME question takes \QwenTTFTVMME~s to the first token,
of which the vision encoder takes \QwenEncVMME~s (\cref{fig:breakdown}).
On the same model and GPU,
an image question from MMMU~\cite{yue2024mmmu} takes an estimated \TTFTEstImageQA~ms,
and a text-only question from MMLU-Pro~\cite{wang2024mmlupro} takes an estimated \TTFTEstTextQA~ms,
so the video question takes about $\TTFTEstRatioImageQA{}\times$ and $\TTFTEstRatioTextQA{}\times$ as long, respectively.
The number of visual tokens also grows quickly with the length of the video.
Two minutes of 1080p video sampled at 1 FPS
produces
122k visual tokens for Qwen3.5%
.
As a reference,
this is
as many tokens as the whole book of \emph{Harry Potter and the Chamber of Secrets}~\cite{rowling1998chamber}
(85k words~\cite{teachingbooks_chamber,wordcounter_hp,hplexicon_novels}).

For a given question,
most of these patches are not needed.
Background regions are irrelevant to the question,
and so are events that the question does not ask about.
Removing them reduces the cost while keeping the answer unchanged.
Existing pruners remove redundancy without considering the question, or select frames and patches separately.
Within a frame,
they rank tokens by attention scores or token similarity \cite{fastv,sparsevlm,yang2025visionzip,dycoke},
score patches with a scout trained for image--text matching \cite{li2026vista},
or select the patches that best reconstruct the video \cite{shi2026autogaze}.
Across frames,
they remove content that repeats between neighboring frames regardless of the question \cite{dycoke,choudhury2024rlt,shi2026autogaze},
or first select the frames that match the question and then prune within them \cite{li2026vista,tang2025aks}.
Frame selectors that reason about the temporal relation in the question,
\eg, ``what happens after X?'',
select whole frames \cite{wang2025videoitg,guo2025logic}.
These approaches either leave the question out of patch selection or decide spatial and temporal relevance separately.

\begin{figure}[t]
\centering
\input{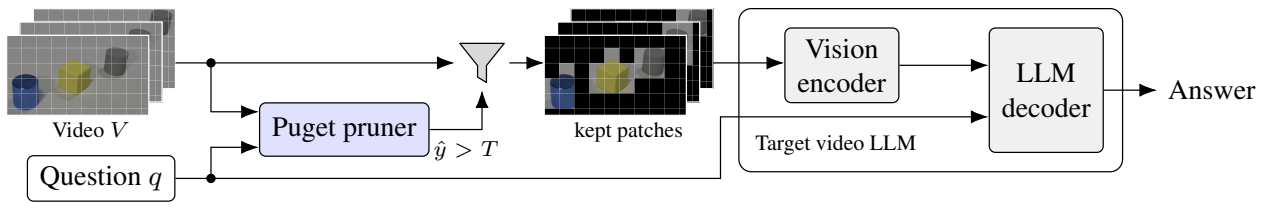}
\caption{
\method
estimates a keep probability $\hat{y}$ for every patch of
every frame from
the video and the question.
Only the patches with $\hat{y} > T$ go through the vision encoder
of the target model.
}
\label{fig:arch}
\end{figure}

Deciding both together requires training data that labels which patches a question needs,
both spatially and temporally,
but no such data exists at a large scale.
We therefore build such training data from existing datasets
and design a model that learns from
it which patches a question needs.

We present \method{},
a patch pruner that scores each patch by its spatial and temporal relevance to the question (\cref{fig:arch}).
We call the video LLM that \method{} prunes for the \emph{target model}.
Spatially,
\method{} discards patches that are visually irrelevant to the question.
Temporally,
it compares frames to find the events that the question refers to
and discards patches from unrelated events,
\eg, the beginning of the video when the question asks about its end,
or the frames before an event when the question asks what happens after it.
\method{} prunes before vision encoding and keeps a low-resolution thumbnail per frame (\cref{sec:implementation}).

We train \method{} in three steps.
First,
we pretrain its spatial-relevance module on image segmentation datasets (COCO, LVIS, BDD100K, Cityscapes),
turning masks into questions and patch labels with prompt templates
\cite{lu2026visualprimitives}.
Second,
we pretrain its temporal-relevance module on video questions from LLaVA-Video-178K~\cite{zhang2025llavavideo} and VideoMarathon~\cite{lin2025videomarathon},
with temporal labels distilled from a large reasoning MLLM
(Muse Spark 1.3~\cite{meta2026musespark13}),
which marks the time windows that each question depends on.
Third,
we fine-tune both modules on the preferences of the target model (Qwen3.5-9B~\cite{qwen35}).
For each question,
we search for the smallest tested
spatial and temporal masks
with which the target model still answers correctly.
We use these masks as labels to train both modules on the same questions,
teaching them to balance their influence on patch selection.

In sum,
we make the following contributions.

\begin{itemize}
\item \textbf{A spatiotemporal patch pruner.}
\method{} decides the spatial and the temporal relevance of every patch to the question together,
before the vision encoder,
in one pass over the video (\cref{sec:method}).

\item \textbf{Training without patch-level video labels.}
We turn segmentation masks into question-relevance labels with prompt templates,
distill from a reasoning model the time windows that the temporal relations of each question refer to,
and fine-tune both modules on labels verified by the target model to balance their influence on patch selection (\cref{sec:stage1,sec:stage2,sec:stage3}).

\item \textbf{An evaluation on 4 benchmarks,}
where \method{} matches the accuracy of Vista-LLM and AutoGaze with up to \PriorMatchSpeedHi{}$\times$ lower TTFT,
and improves accuracy by up to \VistaLatGainHi{} percentage points over Vista-LLM at matched TTFT (\cref{sec:results}).
\end{itemize}

\section{Background}
\label{sec:related}

Prior work reduces the visual tokens of video LLMs either by their redundancy,
regardless of the question,
or by their relevance to the question.
We study the latter,
and in particular how to decide the spatial and the temporal relevance of each patch together.
We also discuss how learned token selectors learn from the model that consumes their tokens.

\para{Question-agnostic reduction.}
Many methods remove the visual tokens that are redundant,
without looking at the question.
VisionZip~\cite{yang2025visionzip} keeps the dominant tokens of a frame and merges the rest,
token merging~\cite{tome} combines similar tokens,
and DyCoke~\cite{dycoke} merges the tokens that repeat across neighboring frames.
Masked autoencoders show that a vision transformer can encode a sparse subset of patches~\cite{he2022mae,tong2022videomae}.
Run-length tokenization~\cite{choudhury2024rlt} and AutoGaze~\cite{shi2026autogaze} put this into practice,
removing the patches that are redundant in space or time before the vision encoder%
.
We adopt the same idea of encoding a sparse subset of patches,
and study how to choose the subset by its relevance to the question,
both in space and in time.

\para{Question-aware reduction.}
Other methods use the question to decide which tokens or frames to keep.
FastV~\cite{fastv} and SparseVLM~\cite{sparsevlm} keep the visual tokens that receive the most attention inside the LLM,
which also processes the question.
Vista-LLM~\cite{li2026vista} allocates a token budget to each frame from the similarity between the frame and the question,
and then scores the patches within each frame with a scout model.
Keyframe selectors,
such as AKS~\cite{tang2025aks}, FOCUS~\cite{zhu2025focus}, and QCA~\cite{peng2026qca},
score each frame by how well it matches the question with an image--text matching model.
Vista-LLM and these keyframe selectors judge a frame the same way that they would judge a patch,
by how much it looks related to the question.
Their temporal pruning is therefore spatial pruning applied to whole frames.
We instead study the temporal relations in the question,
which make a frame relevant because of when it occurs,
\eg, at the beginning of the video,
even when the frame does not look related to the question.
Logic-in-Frames~\cite{guo2025logic} searches for frames in rounds,
and relates the objects of the question by co-occurrence and temporal proximity.
VideoITG~\cite{wang2025videoitg} trains a frame selector built on a video LLM,
with labels that GPT-4o produces from the temporal relations in the question.
\method{} learns these relations with a lightweight network that scores every patch in one pass,
and fine-tunes it on the preferences of the target model.

\para{Learning from the target model.}
Learned token selectors take their training signal from the model that consumes the selected tokens.
DynamicViT~\cite{rao2021dynamicvit} trains its selectors end-to-end with the task loss,
fine-tuning the vision transformer with them,
and AdaFocus~\cite{wang2021adafocus} trains a policy with reinforcement learning to select one region of each frame.
We study how to learn from a frozen target model through its answers alone,
searching for the
smallest tested spatial and temporal masks
with which it still answers correctly
and training the pruner on them as labels (\cref{sec:stage3}).
This search needs neither gradients through the target model nor reinforcement learning,
as the target model only answers questions.

\section{Problem Definition}
\label{sec:task}

Consider a user who asks a target model \targetmodel{} a question about a video.
The input is the video,
sampled at 1 frame per second,
and the question text $q$,
including the answer choices.
We denote the sampled video as $V = \{(I_f, \tau_f)\}_{f=1}^{F}$,
where frame $I_f$ is shown at time $\tau_f$ (in seconds).
The goal of
\method{}
is to reduce the number of visual tokens that \targetmodel{} processes
while maintaining its answer's correctness.

\targetmodel{} divides each frame into an $h \times w$ grid of patches,
and each patch covers a $p \times p$-pixel region of the frame.
\method{} treats one patch as the unit of pruning,
so removing one patch removes exactly one visual token from the LLM's input
(\eg, Qwen3.5 encodes $32 \times 32$-pixel patches into one token, so $p = 32$).
We denote the patch at row $i$ and column $j$ of frame $f$ by its position $(f, i, j)$.

The
pruner $\mathcal{G}_\theta$ estimates,
for each patch,
the probability that the patch should be kept for answering the question.
We define the pruner's output as
\begin{align*}
\hat{y} = \mathcal{G}_\theta(V, q) \in [0, 1]^{F \times h \times w},
\end{align*}
where $\hat{y}_{f,i,j}$ is the keep probability of patch $(f, i, j)$
and $\theta$ are the pruner's parameters.
A higher keep probability means the patch is more relevant to the question.
\method{} keeps a patch if its keep probability is greater than a threshold $T$;
otherwise,
\method{} prunes the patch,
and the pruned patch never reaches the LLM.
The threshold $T$ is a configuration parameter that trades accuracy for throughput.

\section{Method}
\label{sec:method}

This section describes \method{}'s architecture, training, and implementation.
\cref{sec:overview} gives an overview of the pruner, a Q-Former-style network
adapted to classify each patch.
Each pruner layer has a spatial-relevance module (\cref{sec:spatial}) that scores patches within a frame against the question,
and a temporal-relevance module (\cref{sec:temporal}) that compares frames across time to find the moments the question refers to.
We train the pruner in three stages,
with spatial pretraining (\cref{sec:stage1}),
temporal pretraining (\cref{sec:stage2}),
and preference fine-tuning with labels verified by its target model \targetmodel{} (\cref{sec:stage3}).
Finally, \cref{sec:implementation} describes how we integrate \method{} with \targetmodel{}.

\subsection{\method{} Pruner overview}
\label{sec:overview}

\method{} first passes each sampled frame through a vision encoder
and the question through a text encoder.
The vision encoder turns each frame $I_f$ into one token per patch,
$O_f = \mathrm{Encoder}_v(I_f) \in \mathbb{R}^{P \times d}$,
where $P = h w$ is the number of patches in a frame
and $d$ is the hidden size.
The text encoder turns the question into text tokens,
$W = \mathrm{Encoder}_t(q)$.

The design of the pruner follows the Q-Former of BLIP-2 and InstructBLIP \cite{li2023blip2,instructblip}.
Q-Former was originally designed to compress many visual tokens into a few query tokens.
We instead use it for per-patch classification.
As in Q-Former,
a set of learned query vectors interacts with the text tokens,
so that the queries carry what the question asks for.
In the original Q-Former,
the queries attend to the visual tokens,
which gives one summary token per query for the whole image.
In \method{},
each patch attends to the queries instead,
which gives one output per patch.
The pruner needs one output per patch to classify each patch as keep or prune.

The following analogy motivates this design.
The queries hold what the question asks for.
In the original Q-Former,
each query asks every patch what it looks like
and collects the answers into one summary of the image.
In \method{},
each patch asks the queries whether it is relevant to the question,
and the answer decides whether the patch is kept.
Because each patch asks for itself,
the information flows directly from each patch to its own keep probability.

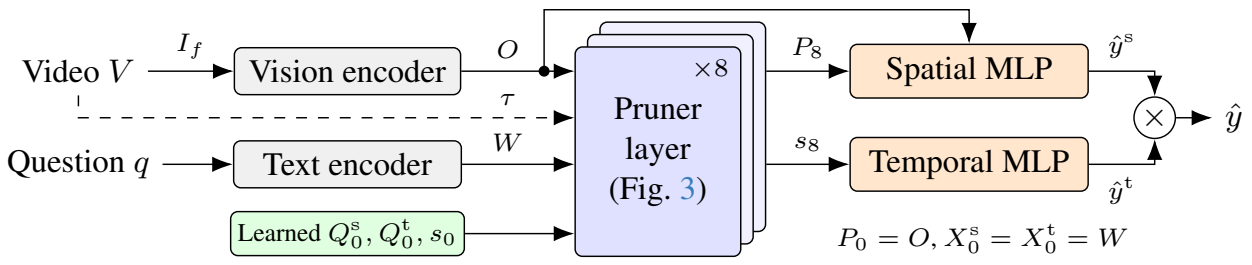
\begin{figure}[t]
\centering
\resizebox{\columnwidth}{!}{%
\begin{tikzpicture}[
  font=\small,
  box/.style={draw, rounded corners=2pt, minimum height=8mm, align=center, inner xsep=4pt},
  arr/.style={-{Latex[length=2mm]}},
  lab/.style={font=\scriptsize},
]
\node[box, fill=gray!12, minimum height=0mm, anchor=north] (venc) at (2.6,0.35) {Vision encoder};
\path let \p1 = ($(venc.east)-(venc.west)$) in \pgfextra{\xdef\encw{\x1}};
\node[box, fill=gray!12, minimum height=0mm, minimum width=\encw] (tenc) at ([yshift=-0.9cm]venc.center) {Text encoder};
\node (video) at (0,0 |- venc) {Video $V$};
\node (q) at (0,0 |- tenc) {Question $q$};
\coordinate (tauy) at ($(venc.south)!0.5!(tenc.north)$);
\coordinate (ltop) at ($(tenc.south)+(tauy)-(venc.south)$);
\node[draw, rounded corners=2pt, fill=green!12, font=\scriptsize, align=center, inner sep=2pt, minimum width=\encw, anchor=north] (learned) at (ltop) {Learned $Q^{\mathrm{s}}_0, Q^{\mathrm{t}}_0, s_0$};
\coordinate (qfbl) at (4.8,0 |- learned.south);
\foreach \k in {2,1} {
  \draw[rounded corners=2pt, fill=blue!6] ($(qfbl)+(0.12*\k,0.12*\k)$) rectangle ($(6.4,0.35)+(0.12*\k,0.12*\k)$);
}
\coordinate (qftr) at (6.4,0.35);
\node[draw, rounded corners=2pt, fill=blue!12, inner sep=0pt, align=center, fit=(qfbl) (qftr)] (qf) {};
\node[align=center] at (qf.center) {Pruner\\layer\\(\cref{fig:layer})};
\node[lab, anchor=north east] at (qf.north east) {$\times 8$};
\node[box, fill=orange!20, minimum height=0mm, minimum width=2.3cm, anchor=west] (mlp) at (7.45,0 |- venc) {Spatial MLP};
\node[box, fill=orange!20, minimum height=0mm, minimum width=2.3cm, anchor=west] (mlpt) at (7.45,0 |- tenc) {Temporal MLP};
\node[draw, circle, inner sep=0pt, minimum size=4mm] (prod) at (10.4,0 |- tauy) {$\times$};
\node[anchor=west] (yhat) at ([xshift=0.35cm]prod.east) {$\hat{y}$};
\node[lab, align=left, anchor=north west] at (7.2,0 |- learned.north) {$P_0 = O$,\ $X^{\mathrm{s}}_0 = X^{\mathrm{t}}_0 = W$};
\draw[arr] (video) -- node[lab, above] {$I_f$} (venc);
\draw[arr, dashed] (video.south) |- (qf.west |- tauy);
\draw[arr] (q) -- (tenc);
\draw[arr] (venc.east) -- (qf.west |- venc.east);
\draw[arr] (tenc.east) -- (qf.west |- tenc.east);
\node[lab, above] at (4.15,0 |- venc) {$O$};
\node[lab, above] at (4.15,0 |- tauy) {$\tau$};
\node[lab, above] at (4.15,0 |- tenc) {$W$};
\draw[arr] (learned.east) -- (qf.west |- learned.east);
\draw[arr] ([xshift=0.24cm]qf.east |- mlp.west) -- node[lab, above] {$P_8$} (mlp.west);
\fill (4.5,0 |- venc) circle (1.5pt);
\draw[arr] (4.5,0 |- venc) -- (4.5,0.71) -| (mlp.north); %
\draw[arr] ([xshift=0.24cm]qf.east |- mlpt.west) -- node[lab, above] {$s_8$} (mlpt.west);
\draw[arr] (mlp.east) -| node[lab, above, pos=0.25] {$\hat{y}^{\mathrm{s}}$} (prod.north);
\draw[arr] (mlpt.east) -| node[lab, below, pos=0.25] {$\hat{y}^{\mathrm{t}}$} (prod.south);
\draw[arr] (prod.east) -- (yhat.west);
\end{tikzpicture}%
}%
\caption{The \method{} pruner (\cref{sec:overview}).
Frozen vision/text encoders.%
}
\label{fig:pruner}
\end{figure}

\method{} has $n_s$ learned spatial queries $Q^{\mathrm{s}}$ and $n_t$ learned temporal queries $Q^{\mathrm{t}}$.
Each set of queries works with its own copy of the text tokens,
$X^{\mathrm{s}}$ for the spatial queries and $X^{\mathrm{t}}$ for the temporal queries.
Both $X^{\mathrm{s}}$ and $X^{\mathrm{t}}$ start as the text encoder's output $W$.
They become different after the first layer,
because the spatial module updates only $Q^{\mathrm{s}}$ and $X^{\mathrm{s}}$ (\cref{sec:spatial}),
and the temporal module updates only $Q^{\mathrm{t}}$ and $X^{\mathrm{t}}$ (\cref{sec:temporal}).
The pruner stacks 8 Q-Former layers (\cref{fig:pruner}).
Each layer updates both sets of queries,
both copies of the text tokens,
the patch tokens $P_f$ of each frame,
and one temporal state $s_f$ per frame.
After the last layer,
a spatial scorer head (an MLP) takes each patch's encoder token and its final patch token,
and outputs the patch's spatial keep logit $z^{\mathrm{s}}_f$;
a temporal scorer head (an MLP) takes each frame's final state,
and outputs the frame's temporal keep logit $z^{\mathrm{t}}_f$.
The keep probability $\hat{y}_f$ of a patch is the product of its spatial probability and its frame's temporal probability.
Formally,
\begin{align*}
X^{\mathrm{s}}_{0} &= X^{\mathrm{t}}_{0} = W, \quad P_{0,f} = O_f, \\
(Q^{\mathrm{s}}_{l}, Q^{\mathrm{t}}_{l}, X^{\mathrm{s}}_{l}, X^{\mathrm{t}}_{l}, P_l, s_l)
&= \mathrm{Layer}_l(Q^{\mathrm{s}}_{l-1}, Q^{\mathrm{t}}_{l-1},
X^{\mathrm{s}}_{l-1},
\\
&\qquad\quad
X^{\mathrm{t}}_{l-1}, P_{l-1}, s_{l-1};\, \tau), \\
z^{\mathrm{s}}_f &= \mathrm{MLP}_{\mathrm{s}}\big([O_f;\, P_{8,f}]\big), \\
z^{\mathrm{t}}_f &= \mathrm{MLP}_{\mathrm{t}}(s_{8,f}), \\
\hat{y}_f &= \sigma(z^{\mathrm{s}}_f)\, \sigma(z^{\mathrm{t}}_f),
\end{align*}
where $l = 1, \dots, 8$,
$P_l$ and $s_l$ collect the patch tokens and the states of all frames,
with $P_{l,f}$ and $s_{l,f}$ those of frame $f$,
$Q^{\mathrm{s}}_{0}$ and $Q^{\mathrm{t}}_{0}$ are the learned queries,
and $\tau = (\tau_1, \dots, \tau_F)$ are the frame timestamps
for the temporal RoPE~\cite{su2024roformer} (\cref{sec:temporal}).

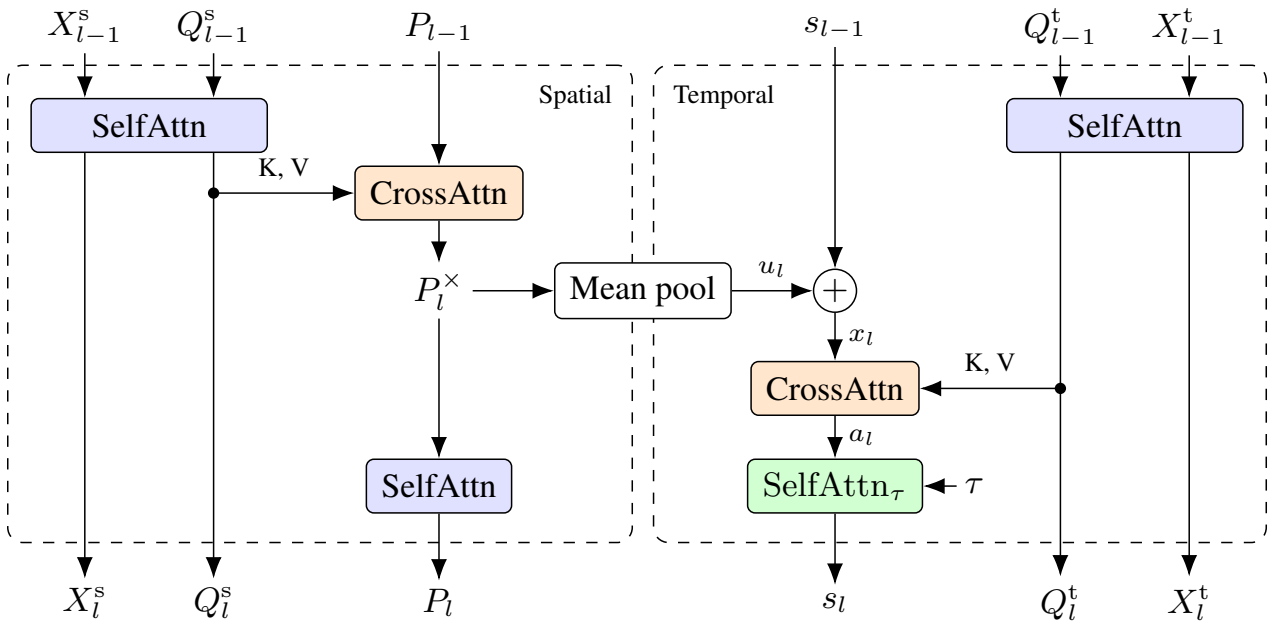
\begin{figure}[t]%
\centering%
\resizebox{\columnwidth}{!}{%
\begin{tikzpicture}[
  y=0.7cm,
  font=\small,
  op/.style={draw, rounded corners=2pt, minimum height=5mm, inner xsep=4pt, fill=white},
  var/.style={inner sep=2pt},
  add/.style={draw, circle, inner sep=0pt, minimum size=4mm, fill=white},
  arr/.style={-{Latex[length=2mm]}},
  sa/.style={op, fill=blue!12},      %
  ca/.style={op, fill=orange!20},    %
  sat/.style={op, fill=green!18},    %
  mod/.style={draw, dashed, rounded corners=4pt, inner sep=6pt},
]
\def\outy{-7.65} %
\node[var] (xsin) at (-0.30,0) {$X^{\mathrm{s}}_{l-1}$};
\node[var] (qsin) at (0.90,0) {$Q^{\mathrm{s}}_{l-1}$};
\node[sa, minimum width=2.2cm] (qssa) at (0.30,-1.3) {SelfAttn};
\node[var] (xsout) at (-0.30,\outy) {$X^{\mathrm{s}}_l$};
\node[var] (qsout) at (0.90,\outy) {$Q^{\mathrm{s}}_l$};
\node[var] (pin) at (3,0) {$P_{l-1}$};
\node[ca] (pca) at (3,-2.2) {CrossAttn};
\node[var] (px) at (3,-3.5) {$P^{\times}_l$};
\node[sa] (psa) at (3,-6.1) {SelfAttn};
\node[var] (pout) at (3,\outy) {$P_l$};
\node[var] (sin) at (6.69,0) {$s_{l-1}$};
\node[op] (pool) at (4.9,-3.5) {Mean pool};
\node[add] (tadd) at (6.69,-3.5) {$+$};
\node[ca] (tca) at (6.69,-4.8) {CrossAttn};
\node[sat] (tsa) at (6.69,-6.1) {$\mathrm{SelfAttn}_{\tau}$};
\node[var] (tau) at (7.99,-6.1) {$\tau$};
\node[var] (sout) at (6.69,\outy) {$s_l$};
\node[var] (qtin) at (8.79,0) {$Q^{\mathrm{t}}_{l-1}$};
\node[var] (xtin) at (9.99,0) {$X^{\mathrm{t}}_{l-1}$};
\node[sa, minimum width=2.2cm] (qtsa) at (9.39,-1.3) {SelfAttn};
\node[var] (qtout) at (8.79,\outy) {$Q^{\mathrm{t}}_l$};
\node[var] (xtout) at (9.99,\outy) {$X^{\mathrm{t}}_l$};
\draw[arr] (xsin) -- (xsin |- qssa.north);
\draw[arr] (qsin) -- (qsin |- qssa.north);
\draw[arr] (qssa.south -| xsout) -- (xsout);
\draw[arr] (qssa.south -| qsout) -- (qsout);
\fill (0.90,-2.2) circle (1.5pt);
\draw[arr] (0.90,-2.2) -- node[above, font=\scriptsize] {K, V} (pca);
\draw[arr] (pin) -- node[right, font=\scriptsize] {} (pca);
\draw[arr] (pca) -- (px);
\draw[arr] (px) -- (psa);
\draw[arr] (psa) -- (pout);
\draw[arr] (px) -- (pool);
\draw[arr] (pool) -- node[above, font=\scriptsize] {$u_l$} (tadd);
\draw[arr] (sin) -- (tadd);
\draw[arr] (tadd) -- node[right, font=\scriptsize] {$x_l$} (tca);
\draw[arr] (tca) -- node[right, font=\scriptsize] {$a_l$} (tsa);
\draw[arr] (tau) -- (tsa);
\draw[arr] (tsa) -- (sout);
\draw[arr] (qtin) -- (qtin |- qtsa.north);
\draw[arr] (xtin) -- (xtin |- qtsa.north);
\draw[arr] (qtsa.south -| qtout) -- (qtout);
\draw[arr] (qtsa.south -| xtout) -- (xtout);
\fill (8.79,-4.8) circle (1.5pt);
\draw[arr] (8.79,-4.8) -- node[above, font=\scriptsize] {K, V} (tca);
\coordinate (sbot) at (4.59,-6.55);
\coordinate (tleft) at (5.21,-3.5);
\coordinate (stop) at (3,-0.80);
\coordinate (tbot) at (6.69,-6.55);
\coordinate (ttop) at (6.69,-0.80);
\begin{scope}[on background layer]
\node[mod, fit=(qssa) (pca) (px) (psa) (sbot) (stop)] (smod) {};
\node[mod, fit=(qtsa) (tleft) (tadd) (tca) (tsa) (tbot) (ttop)] (tmod) {};
\end{scope}
\node[anchor=north east, font=\scriptsize] at ([xshift=-2pt, yshift=-2pt]smod.north east) {Spatial};
\node[anchor=north west, font=\scriptsize] at ([xshift=2pt, yshift=-2pt]tmod.north west) {Temporal};
\end{tikzpicture}%
}%
%
\caption{One pruner layer. The spatial-relevance module (\cref{sec:spatial}) updates the patch tokens;
the temporal-relevance module (\cref{sec:temporal}) reads their per-frame mean and updates the frame states.}%
\label{fig:layer}%
\end{figure}

We redesign the Q-Former layer for per-patch binary classification.
Each layer has a spatial-relevance module (\cref{sec:spatial})
and a temporal-relevance module (\cref{sec:temporal}, \cref{fig:layer})%
.

\subsection{Spatial-relevance module}
\label{sec:spatial}

The spatial-relevance module finds the patches in a frame that are relevant to the question.
It processes each frame independently,
so we omit the frame index $f$ in this section.
Each layer $l$ of the module has three steps.

\textbf{Query--text self-attention.}
The spatial queries and their text tokens attend to each other.
As in Q-Former,
this step lets the queries read the question
and carry what it asks for.

\textbf{Patch-to-query cross-attention.}
Each patch attends to the updated spatial queries\footnote{$\mathrm{CrossAttn}(A, B)$ takes queries from $A$ and keys and values from $B$.}.
In the analogy of \cref{sec:overview},
this step is where each patch asks the queries whether it is relevant.

\textbf{Patch self-attention.}
The patches of the frame attend to each other.
This step shares information among the patches of the same frame,
so the relevance of a patch can depend on the patches around itself.
Formally,
\begin{align*}
[Q^{\mathrm{s}}_{l}; X^{\mathrm{s}}_{l}] &= [Q^{\mathrm{s}}_{l-1}; X^{\mathrm{s}}_{l-1}]
+ \mathrm{SelfAttn}([Q^{\mathrm{s}}_{l-1}; X^{\mathrm{s}}_{l-1}]), \\
P^{\times}_l &= P_{l-1} + \mathrm{CrossAttn}(P_{l-1}, Q^{\mathrm{s}}_{l}), \\
P_l &= P^{\times}_l + \mathrm{SelfAttn}(P^{\times}_l),
\end{align*}
where $P^{\times}_l$ are the patch tokens after the cross-attention.
After the last layer,
the spatial scorer head in \cref{sec:overview} turns each patch's encoder token $O_{f,p}$
and final patch token $P_{8,f,p}$ into its spatial keep logit $z^{\mathrm{s}}_{f,p}$.

\subsection{Temporal-relevance module}
\label{sec:temporal}

This
module finds frames relevant to the question.
The spatial-relevance module
sees one frame at a time,
so it cannot tell if a frame is near the beginning or the end of the video,
or if it comes before or after an event in the question.
The temporal-relevance
module keeps one state per frame,
$s_l \in \mathbb{R}^{F \times d}$,
and lets the frames attend to each other.

We build temporal reasoning on question-conditioned spatial representations so the temporal module can locate the event referred to by the question.
It can then determine which frames occur before or after that event.
This design also lets us pretrain the spatial module on images and add temporal reasoning without changing its patch representations.
In each layer $l$,
the temporal-relevance module
runs next to the spatial-relevance module in five steps.

\textbf{Frame pooling.}
The module averages the patch tokens of each frame after the
cross-attention of the spatial-relevance module,
which gives one summary $u_{l,f}$ per frame.

\textbf{State update.}
The module adds the frame summaries to the frame states from the previous layer,
so the states carry information across layers.
The initial state $s_0$ is a learned temporal position encoding,
interpolated to $F$ frames~\cite{bayer2023flexivit},
so that each frame knows its position relative to the video.

\textbf{Query--text self-attention.}
The temporal queries and their text tokens attend to each other
so that the temporal queries carry the temporal part of the question.

\textbf{Frame-to-query cross-attention.}
Each frame state attends to the updated temporal queries.
Following the analogy of \cref{sec:overview},
each frame asks the queries what temporal relation the question is looking for.

\textbf{Cross-frame self-attention.}
The frame states attend to each other,
with
RoPE~\cite{su2024roformer} of the frame timestamps $\tau$ on the queries and keys.
RoPE makes the attention depend on the time between
frames,
so a frame can tell which frames come before and after it, and by how many seconds.
Formally,
\begin{align*}
u_{l,f} &= \tfrac{1}{P} \textstyle\sum_{p} P^{\times}_{l,f,p}, \\
x_l &= s_{l-1} + u_l, \\
[Q^{\mathrm{t}}_{l}; X^{\mathrm{t}}_{l}] &= [Q^{\mathrm{t}}_{l-1}; X^{\mathrm{t}}_{l-1}]
+ \mathrm{SelfAttn}([Q^{\mathrm{t}}_{l-1}; X^{\mathrm{t}}_{l-1}]), \\
a_l &= x_l + \mathrm{CrossAttn}(x_l, Q^{\mathrm{t}}_{l}), \\
s_l &= a_l + \mathrm{SelfAttn}_{\tau}(a_l),
\end{align*}
where $\mathrm{SelfAttn}_{\tau}$ is the cross-frame self-attention with timestamp RoPE.
After the last layer,
the temporal scorer head in \cref{sec:overview} turns each frame's final state $s_{8,f}$
into its temporal keep logit $z^{\mathrm{t}}_f$.

\subsection{Training stage 1: spatial pretraining}
\label{sec:stage1}

Stage 1 pretrains the spatial-relevance module to judge which patches of an image are relevant to a text question.
Each training example
needs
(1) an image,
(2) a text prompt,
and (3) a pruning label for every patch,
which is 1 if the patch shows what the prompt asks about and 0 otherwise.
However,
no existing dataset provides such pruning labels.

Therefore,
we present a new method for constructing an image--question relevance dataset from existing image segmentation datasets.
A segmentation dataset provides images, segmentation masks, and class labels.
Given an image $I$ and a set of classes $C$,
the dataset provides a mask $M_C$ that covers the pixels of $I$ that show any class in $C$.
We turn this pixel mask into a patch label.
Let $R_i$ be the pixels covered by patch $i$ of $I$.
Patch $i$ is relevant to $C$ if it overlaps $M_C$ by at least a fraction $\gamma = \PatchGamma$ of its area,
\begin{align*}
y_i^{\mathrm{s}} = \mathds{1}\big[\, |R_i \cap M_C| \ge \gamma\, |R_i| \,\big].
\end{align*}

However,
our training objective is not to map patches to classes,
but to predict whether each patch is relevant to a text question $q$.
We therefore turn the set of classes $C$ into a question $q$ with a prompt template~\cite{lu2026visualprimitives},
\eg, ``Locate \{target\} in the image.'' or ``How many \{targets\} are in this image?''.
Each training example is then the triple $(I, q, y^{\mathrm{s}})$.

\para{Dataset.}
We build our dataset from COCO, LVIS, BDD100K, and Cityscapes \cite{coco,lvis,yu2020bdd100k,cordts2016cityscapes},
using their pixel masks and class labels.
The supplementary material lists all 16 prompt templates.
70\% of the questions ask about classes that are present in the image,
and 30\% ask about classes that are absent,
for which every patch has label 0.
30\% of the absent questions are hard negatives,
which ask about an absent class that is close to a present class in a text embedding space.
For example,
if the image shows a truck and the question asks about a car,
the pruner should keep no patch of the truck.
In total,
we generate 500k training and 50k validation
samples,
each at
2
image resolutions.

\para{Loss.}
We train the pruner with the per-patch binary cross-entropy against the patch labels $y^{\mathrm{s}}$,
averaged over the patches%
.
For an image with $P$ patches,
\begin{align*}
\mathcal{L}^{\mathrm{s}} &= -\frac{1}{P} \sum_{i=1}^{P} \big[w_{\scriptscriptstyle +}\, y_i^{\mathrm{s}} \log \hat{y}_i^{\mathrm{s}}
+ (1 - y_i^{\mathrm{s}})\log(1 - \hat{y}_i^{\mathrm{s}})\big],
\end{align*}%
where $\hat{y}_i^{\mathrm{s}} = \sigma(z_i^{\mathrm{s}})$.
Positive patches are rare,
so the positive weight $w_{\scriptscriptstyle +} = \SegPosW{}$ is the ratio of the negative to the positive fraction of patches,
averaged over training images.

\para{Frozen encoders.}
We use SigLIP2 \cite{tschannen2025siglip2} as the vision encoder $\mathrm{Encoder}_v(I)$ and the text encoder $\mathrm{Encoder}_t(q)$,
and we keep both encoders frozen,
as
SigLIP2 is already well trained on large image--text data.
Stage 1 therefore trains only the Q-Former layers and the spatial scorer head,
which learn to align the question with the patches
and to output the relevance of each patch.

\subsection{Training stage 2: temporal pretraining}
\label{sec:stage2}

Stage 2 trains the temporal-relevance module to judge which frames of a video are relevant to a question,
while the stage-1 model stays frozen,
so the pruner keeps the spatial relevance learned in stage 1.
Each training example therefore needs a video $V$,
a question $q$,
and a temporal label $y^{\mathrm{t}}_f$ that indicates whether frame $f$ is relevant to the question.

However,
no existing dataset labels which frames a video question depends on,
in particular through temporal relations such as
``at the end'' or ``after X''.
The construction of stage 1 does not apply either,
because segmentation datasets and our prompt templates
have
no
notion of time.

We present a new method for generating pruning labels from existing video question-answering datasets,
which are used to train regular video LLMs~\cite{an2026llavaov2,zhu2025internvl3,chen2025internvl25}.
These datasets have the opposite problem from stage 1.
They come with videos and text questions,
but not with relevance masks.

\para{Generating temporal labels.}
We distill temporal labels from a large teacher model \teachermodel{} (Muse Spark 1.3 in our case).
For a question $q$ about a video $V$ of duration $D$,
\teachermodel{} proposes a set of time windows
that it needs to answer the question.
The set $W \subseteq [0, D]$ denotes the timestamps covered by these windows.
The temporal label of frame $f$ is
\begin{align*}
y^{\mathrm{t}}_f = \mathds{1}\big[\, \tau_f \in W \,\big].
\end{align*}
\teachermodel{} watches a silent copy of every video,
as the pruner sees only the frames.
Every question is multiple choice%
.

The distillation pipeline has 4 steps (\cref{supp:stage2}).
\teachermodel{} sorts each question by its text,
and only the questions that point to a moment of the video,
through a segment such as ``at the end'', a relation between events such as ``after X'', or a timestamp,
get windows.
We call the other questions \emph{replay} questions,
and all their frames are relevant, $y^{\mathrm{t}}_f = 1$.
We discard a question if \teachermodel{} answers it wrongly from the full video,
or correctly from the question text alone.
\teachermodel{} then proposes conservative windows covering $W$,
\eg, the half of the video that a question about its beginning or end refers to.
We accept $W$ only if \teachermodel{} answers correctly from a copy of the video in which every frame outside $W$ is blacked out.
\teachermodel{} answers this check with minimal reasoning effort,
so that a correct answer has to come from the visual evidence in $W$.

\para{Dataset.}
We distill the temporal multiple-choice questions of LLaVA-Video-178K~\cite{zhang2025llavavideo}
and,
for longer videos,
of VideoMarathon~\cite{lin2025videomarathon}.
We remove every video that
appears in an evaluation benchmark
and split the rest into training and validation sets by video.
With the replay questions, the training and validation sets have \TempTrainRoundedN{} and \TempValRoundedN{} questions.

\para{Training.}
We start from the stage-1 model and freeze the whole spatial pruner,
including the encoders, the spatial-relevance module, and the spatial scorer head.
We train only the new, randomly initialized temporal weights:
the temporal queries and their text tokens,
the initial frame state,
the attention layers of the temporal-relevance module,
and the temporal scorer head.
Because the patch tokens do not depend on the temporal module (\cref{sec:temporal}),
the spatial probabilities stay exactly those of stage 1.
The temporal scorer head is trained with the
binary cross-entropy
over the frames,
\begin{align*}
\mathcal{L}^{\mathrm{t}} &= -\frac{1}{F} \sum_{f=1}^{F} \big[w^{\mathrm{t}}_{\scriptscriptstyle +}\, y^{\mathrm{t}}_f \log \hat{y}^{\mathrm{t}}_f
+ (1 - y^{\mathrm{t}}_f)\log(1 - \hat{y}^{\mathrm{t}}_f)\big],
\end{align*}
where $\hat{y}^{\mathrm{t}}_f = \sigma(z^{\mathrm{t}}_f)$
and the positive weight $w^{\mathrm{t}}_{\scriptscriptstyle +} = \TempPosW{}$ is the ratio of the negative to the positive fraction of frames,
each fraction averaged over the training videos.
The weight is below 1 because
the conservative windows and the replay questions make most frames relevant.

\subsection{Training stage 3: preference fine-tuning}
\label{sec:stage3}

Stages 1 and 2 learn relevance from labels that do not involve \targetmodel{},
segmentation masks for space and the teacher's windows for time.
What these labels mark as relevant is not always what \targetmodel{} needs to answer the question.
The two kinds of labels also come from different data,
so the spatial and the temporal probabilities end up on different scales.
On benchmark videos,
the stage-1 spatial head gives \InfSpatialLowStageOne{}\% of the patches of a video a probability below \InfLow{}
and a few patches a probability near 1,
so the temporal probability of a frame rarely changes which of its patches are kept (\cref{sec:results:ablation}).
Stage 3 addresses both problems.
It fine-tunes both modules toward the preference of \targetmodel{} (Qwen3.5-9B),
so they learn to keep the patches and frames it needs to answer.
Fine-tuning both modules on the same questions with labels verified by \targetmodel{} also adjusts the relative influence of their probabilities.
This makes temporal relevance more influential when ranking spatially relevant patches from different frames.

For each question,
we search for the smallest spatial and temporal masks with which \targetmodel{} still answers correctly
and
discard
it
if no such mask exists.
We generate the spatial and temporal labels separately,
each verified by \targetmodel{}'s answers%
.

\para{Temporal labels.}
The temporal labels refine the stage-2 windows,
with the correctness preference of \targetmodel{}'s answers as the signal.
The windows
hold enough of the video for the teacher \teachermodel{} to answer,
but \targetmodel{} may need more context around them.
For each temporal question,
we widen every window by $\delta$ seconds on both sides,
for $\delta = 2, 2^3, 2^5, \dots$ in turn,
clip it to the video,
and merge windows that overlap.
\targetmodel{}
only sees
the frames inside the widened windows,
whose covered timestamps are denoted by $W_{\delta}$%
.
For the temporal questions, the temporal label uses the smallest $\delta^{\star}$ for which \targetmodel{} answers correctly,
\begin{align*}
y^{\mathrm{t}}_f = \mathds{1}\big[\, \tau_f \in W_{\delta^{\star}} \,\big],
\end{align*}
while the replay questions keep $y^{\mathrm{t}}_f = 1$ for every frame.

\para{Spatial labels.}
The spatial labels are self-distilled from the spatial module of the stage-2 model,
with the correctness preference of \targetmodel{}'s answers as the signal.
For each question,
the spatial module
gives every patch of the video a spatial keep probability $\hat{y}^{\mathrm{s}}_{f,p}$.
For a keep ratio $k \in (0, 1]$,
we keep the fraction $k$ of the patches with the highest $\hat{y}^{\mathrm{s}}_{f,p}$.
For every question,
\targetmodel{} answers from the patches kept at each ratio $k$ in
$\mathcal{K} = \{.1, .2, .3, .4, .6, .8, 1\}$,
with no temporal mask%
.
Let $k^{\star}$ be
the smallest $k$ that reliably gives
correct answers (\cref{supp:stage3}).
We set $y^{\mathrm{s}}_{f,p} = 1$ for patches kept at $k^{\star}$ and $0$ otherwise.

\para{Training.}
We start from the stage-2 model
and train
both modules
with the encoders frozen%
,
on the \PrefTrainRoundedN{} training questions that receive both labels
(\PrefValRoundedN{} for validation).
The loss is
the average of $\mathcal{L}^{\mathrm{s}}$ and $\mathcal{L}^{\mathrm{t}}$ on the new labels.
We stop the gradient where the temporal module reads the patch tokens,
so each loss updates only its own module (\cref{supp:stage3}).

\subsection{Implementation}
\label{sec:implementation}

\method{} runs on the raw frames at half of Qwen3.5's resolution,
so each of its $16 \times 16$-pixel patches matches one Qwen3.5 patch,
and removes patches with keep probability at most $T$ before the vision encoder (\cref{supp:preencoder}).
A sparse packer re-indexes the kept patches for MRoPE~\cite{wang2024qwen2vl}.
\method{} keeps a low-resolution thumbnail per frame,
downsampled by $8\times$ per side,
which costs \CoarseCellPct{}\% of the full-resolution tokens (\cref{supp:thumbnail_design}).
The pruner has $n_s = 16$ spatial and $n_t = 16$ temporal queries,
and
each attention sublayer
is a pre-norm residual block followed by a feed-forward layer.%

\section{Evaluation}
\label{sec:results}

We evaluate how well \method{} trades accuracy for time to first token (TTFT),
comparing it against prior pruners on four video question-answering benchmarks (\cref{sec:results:speed}).
We also ablate its training stages to show what the temporal module and preference fine-tuning each add (\cref{sec:results:ablation}).

\subsection{Experimental setup}
\label{sec:setup}

\para{Target model.}
We use Qwen3.5-9B
as the target model.
We call it Qwen when it runs without pruning.
Its context holds \ContextTokens{} tokens.
When the visual tokens of a video exceed this limit,
Qwen samples fewer frames until they fit.

\para{Benchmarks.}
We evaluate \method{} on
LongVideoBench (\NLVB{} questions),
VideoMME (\NVMME{}),
MVBench (\NMVB{}),
and
HLVid (\NHLV{}),
\NQ{} questions in total~\cite{wu2024lvbench,fu2025videomme,li2024mvbench,shi2026autogaze}.
We sample each video at \SampleFPS{} frame per second, with at least \SampleMinFrames{} and at most \SampleMaxFrames{} frames.
We input every video at its native resolution, capped at \HLVRes{}p.

\para{Metrics.}
We report accuracy against TTFT,
which includes the pruner,
vision encoder, and
LLM prefill
on one Nvidia H200 GPU.

\para{Baselines.}
We compare \method{} with Qwen and two prior pruners,
AutoGaze~\cite{shi2026autogaze} and
Vista-LLM~\cite{li2026vista}.
AutoGaze prunes patches before the vision encoder of its own video LLM, NVILA-8B-HD~\cite{liu2026nvila}.
We run AutoGaze as released, in two configurations.
Since TTFT depends on the size of the input,
AutoGaze\textsuperscript{(N)} takes the videos at their native resolution with the frames sampled as above.
We sweep its task-loss threshold (TLR) from the recommended \AutoGazeT{} down to \AutoGazeTLow{} and up to 1.2, 2.4, and \AutoGazeTHigh{}.
AutoGaze\textsuperscript{(A)} uses the settings that its authors recommend (video resolution, TLR, and gaze ratio).
We take the author reported accuracy.

Vista-LLM prunes and merges the visual tokens of video LLMs~\cite{qwen25vl,li2024llavaov,zhang2025llavavideo} after their vision encoder.
We ported it into Qwen3.5-9B
so that we compare the pruning techniques rather than the base video LLMs.

\para{Operating points.}
To trace the accuracy--TTFT curve of \method{} and compare it with the curves of the baselines,
we sweep the keep ratio $k$ over \SweepKLow{} and from \SweepKFrom{} to \SweepKTo{} in steps of \SweepKStep{} (up to \SweepKToHLV{} on HLVid)%
.
The ablations use $k$ from \AblKMin{} to \AblKMax{}.

\begin{figure}[t]
\centering
\includegraphics[width=\linewidth]{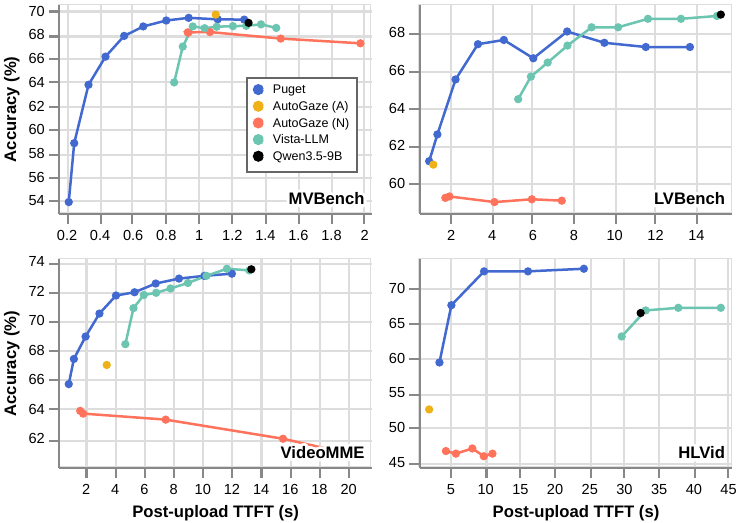}
\caption{Accuracy vs post-upload TTFT of \method{}, Vista-LLM,
AutoGaze, and Qwen3.5-9B on four benchmarks.}
\label{fig:frontier}
\end{figure}

\subsection{Comparison to baselines}
\label{sec:results:speed}
\Cref{fig:frontier} plots the accuracy of each method against its post-upload TTFT.
We say that \method{} matches a setting of a baseline when some setting of \method{} is at least as accurate and no slower,
and we count only the settings on the Pareto front%
.

\method{} cuts TTFT by up to an order of magnitude on VideoMME, LongVideoBench, and MVBench.
At $k = \HeadK{}$,
it is \PugetSpeedKLo{}--\PugetSpeedKHi{}$\times$ faster than
Qwen
and \PugetCostLo{}--\PugetCostHi{} points less accurate.
A larger $k$ trades part of this speedup back for accuracy.
Within \PugetDropTwo{} points of the accuracy of Qwen,
it is \PugetSpeedDropTwoLo{}--\PugetSpeedDropTwoHi{}$\times$ faster;
and within \PugetDropOne{} point, it is \PugetSpeedDropOne{}$\times$ faster on all three.
On MVBench,
\method{} is even more accurate than
Qwen
from $k = \PugetMVBK{}$ on,
where it is \PugetMVBSpeed{}$\times$ faster.

On HLVid, \method{} is both faster and more accurate than
Qwen.
At \HLVRes{}p, no HLVid video fits in
Qwen's context limit,
so
Qwen
keeps a median of \QwenHLVFrames{} of the \HLVFrames{} sampled frames.
\method{} instead scores the patches of every frame and keeps the most relevant ones.
We sweep \method{} and Vista-LLM only up to $k = \SweepKToHLV{}$ on HLVid.
At this ratio, kept patches fit within Qwen3.5-9B's context for every video.
\method{} is more accurate than
Qwen
at every $k$ from \HeadK{} to \SweepKToHLV{}.
At $k = \HeadK{}$,
it is \PugetHLVGain{} points more accurate and \PugetHLVSpeed{}$\times$ faster.

Against Vista-LLM,
\method{} is up to \VistaMatchSpeedHi{}$\times$ faster at the same accuracy,
because Vista-LLM drops and merges tokens after the vision encoder,
so it must encode every patch
before pruning.
The gap is largest on HLVid,
where \method{} at $k = \VistaFastKPuget{}$ is more accurate than Vista-LLM at $k = \VistaFastKVista{}$.
\method{} Pareto-dominates Vista-LLM on MVBench and HLVid.
On LongVideoBench and VideoMME,
it does so up to $k = \VistaEdgeKLVB{}$ and $k = \VistaEdgeKVMME{}$,
where it is up to \VistaEdgeSpeedLVB{}$\times$ and \VistaEdgeSpeedVMME{}$\times$ faster than Qwen.
At slower speedups,
Vista-LLM keeps enough tokens to be more accurate than any setting of \method{},
and at the same TTFT,
\method{} is at most \VistaGapLVB{} points less accurate on LongVideoBench and \VistaGapVMME{} on VideoMME.
At higher speedups, \method{} is always more accurate than Vista-LLM.

\method{} also Pareto-dominates AutoGaze\textsuperscript{(N)} on all four benchmarks,
and is \AGNSpeedLo{}--\AGNSpeedHi{}$\times$ faster at the same accuracy.
On VideoMME, \method{} dominates
AutoGaze\textsuperscript{(A)}
and is \AGAVMMESpeed{}$\times$ faster at the same accuracy.
On LongVideoBench, the two are on par,
as \method{} at $k = \SweepKLow{}$ is only \AGALVBGain{} points more accurate and \AGALVBSpeed{}$\times$ faster.
On MVBench, our best accuracy is \AutoGazeUnmatchedGap{} points below AutoGaze\textsuperscript{(A)}.
On HLVid, AutoGaze\textsuperscript{(A)} is faster than every setting of \method{},
but even the fastest setting of \method{} is \AutoGazeHLVGap{} points more accurate
and \AGAHLVSpeed{}$\times$ slower.
These results are consistent with selecting patches by their relevance to the question,
whereas AutoGaze selects patches to reconstruct the video independently of the question.

\subsection{Model ablation}
\label{sec:results:ablation}

\begin{figure}[t]
\centering
\includegraphics[width=\linewidth]{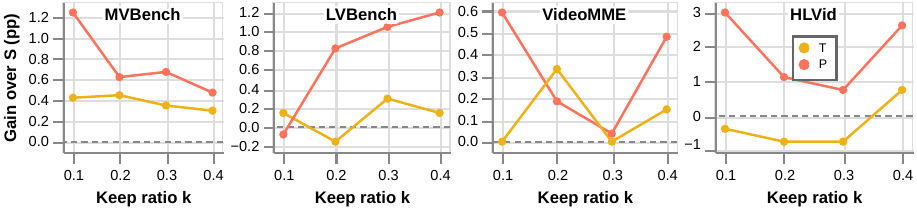}
\caption{Accuracy gain of \modelT{} and \modelP{} over \modelS{} (dashed line)%
.}
\label{fig:ablation}
\end{figure}

\para{Training stages.}
\Cref{fig:ablation} compares the model after each training stage.
We call them \modelS{} after spatial pretraining (stage 1),
\modelT{} after temporal pretraining (stage 2),
and \modelP{} after preference fine-tuning (stage 3), the final \method{}.
At the same keep ratio $k$, the three models keep the same number of visual tokens,
so their accuracies compare directly.
On MVBench, LongVideoBench, and VideoMME,
\modelT{} is \AblTempGainLo{}--\AblTempGainHi{} points more accurate than \modelS{} on average over $k$,
and \modelP{} is another \AblPrefGainLo{}--\AblPrefGainHi{} points more accurate than \modelT{}.
On HLVid, \modelT{} is \AblTempLossHLV{} points less accurate than \modelS{},
but \modelP{} is \AblPrefGainHLV{} points more accurate than \modelT{}, the largest gain on any benchmark.

\begin{figure}[t]
\centering
\includegraphics[width=\linewidth]{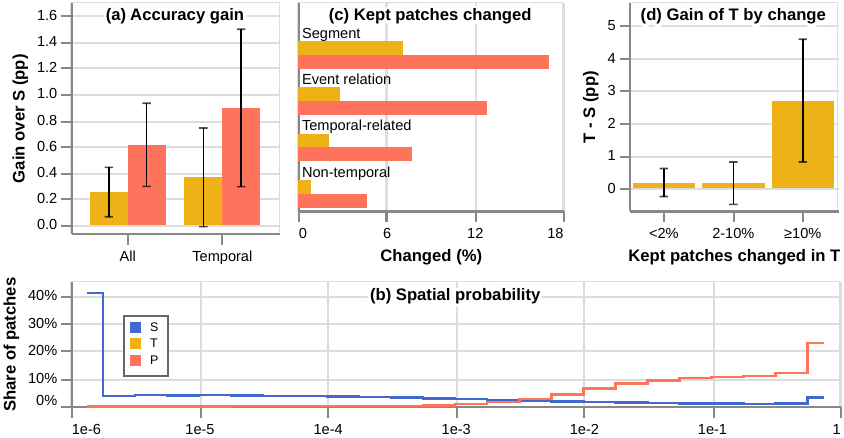}
\caption{The temporal module.
(a) Gain over \modelS{} on all and on temporal questions.
(b) Spatial probabilities of the patches of a video.
(c) Kept patches that the temporal term changes, by question type.
(d) Gain of \modelT{} over \modelS{} on temporal questions, by that change.
Whiskers are \AblCILevel{}\% confidence intervals.}
\label{fig:influence}
\end{figure}

\para{Temporal questions.}
To measure these gains more precisely,
we pool the questions of
MVBench,
VideoMME,
and
LongVideoBench
(\cref{fig:influence}a).
We use Muse Spark 1.3 to identify temporal questions with the same question types used in \cref{sec:stage2}.
Temporal questions refer to a timestamp, a segment of the video, or a relation between events.
Over all questions,
\modelT{} is \AblPoolTemp{} points more accurate than \modelS{} (\AblCILevel{}\% confidence interval $\pm$\AblPoolTempCI{}),
and \AblPoolTempTemporal{} points more accurate on temporal questions.
\modelP{} is \AblPoolFull{} points more accurate than \modelS{} ($\pm$\AblPoolFullCI{}),
and \AblPoolFullTemporal{} points ($\pm$\AblPoolFullTemporalCI{}) on temporal questions.

\para{Why temporal pretraining alone appears to help little.}
\modelT{} keeps the spatial head of \modelS{},
which learned on still images with templated questions.
On benchmark videos,
this head gives \InfSpatialLowStageOne{}\% of the patches of a video a probability below \InfLow{}
and a few patches a probability near one (\cref{fig:influence}b),
so the temporal probability of a frame rarely changes which patches are kept (\cref{supp:skew}).
On the temporal questions,
the temporal term of \modelT{} changes only \InfChangedTemporalStageTwo{}\% of the kept patches (\cref{fig:influence}c).
Where it does change them, however,
it improves the answers.
On the \InfDoseHighShare{}\% of temporal questions where it changes at least \InfDoseHi{}\% of the kept patches,
\modelT{} is \InfDoseHighGain{} points more accurate than \modelS{} ($\pm$\InfDoseHighCI{}),
against \InfDoseLowGain{} points ($\pm$\InfDoseLowCI{}) where it changes less than \InfDoseLo{}\% (\cref{fig:influence}d).

\para{Preference fine-tuning lets the temporal module act.}
To put the two probabilities on a common scale (\cref{sec:stage3}),
stage 3 trains the spatial head on the same training videos and real questions as the temporal head,
using labels that the target model verifies.
These labels come from the same kind of videos and questions as the benchmarks%
.
In \modelP{},
only \InfSpatialLowStageThree{}\% of the patches of a video now have a spatial probability below \InfLow{} (\cref{fig:influence}b),
so a low temporal probability can now push the patches of an irrelevant frame below the patches of the relevant frames.
The temporal term of \modelP{} changes \InfChangedTemporalStageThree{}\% of the kept patches of a temporal question,
\InfChangedRatio{} times as many as in \modelT{} (\cref{fig:influence}c).
It changes the most on questions about a segment of the video
(\InfChangedSegStageThree{}\%, against \InfChangedSegStageTwo{}\% in \modelT{})
and about a relation between events (\InfChangedEventStageThree{}\%, against \InfChangedEventStageTwo{}\%)%
.
The larger effect of the temporal module matches the larger gain on temporal questions,
\AblPoolFullTemporal{} points for \modelP{} over \modelS{} against \AblPoolTempTemporal{} points for \modelT{} (\cref{fig:influence}a).

\genRes{CharOrderK}{.15}
\genRes{CharOrderTokens}{4,704}
\genRes{CharOrderAccuracyS}{0}
\genRes{CharOrderAccuracyT}{0}
\genRes{CharOrderAccuracyP}{100}
\genRes{CharOrderShownS}{.22}
\genRes{CharOrderShownT}{.18}
\genRes{CharOrderLateS}{52.9}
\genRes{CharOrderEarlyT}{33.5}
\genRes{CharOrderLateP}{91.4}
\genRes{CharOrderTemporalEarlyT}{.07}
\genRes{CharOrderTemporalLateT}{.77}
\genRes{CharOrderDraws}{5}
\genRes{CharOrderTemperature}{.7}
\genRes{CharOrderCopyrightYear}{2022}
\genRes{CharOrderVideo}{video\_9770.mp4}
\genRes{CharOrderLicense}{CC BY 4.0}

\begin{figure}[t]
\centering
\footnotesize
\setlength{\tabcolsep}{0pt}
\setlength{\arrayrulewidth}{1.9pt}
\arrayrulecolor{white}
\renewcommand{\arraystretch}{0.4}
\begin{tabular}{@{}>{\raggedright\arraybackslash}m{0.17\linewidth}@{\hspace{3pt}}m{0.76\linewidth}@{\hspace{2pt}}>{\columncolor{black!10}\centering\arraybackslash}m{0.05\linewidth}@{}}
 & \includegraphics[width=\linewidth]{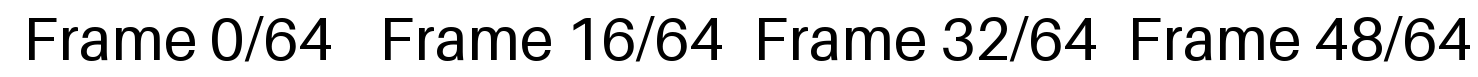} & \cellcolor{white} \\
\modelS{} \incorrect{} \CharOrderAccuracyS{}\% & \includegraphics[width=\linewidth]{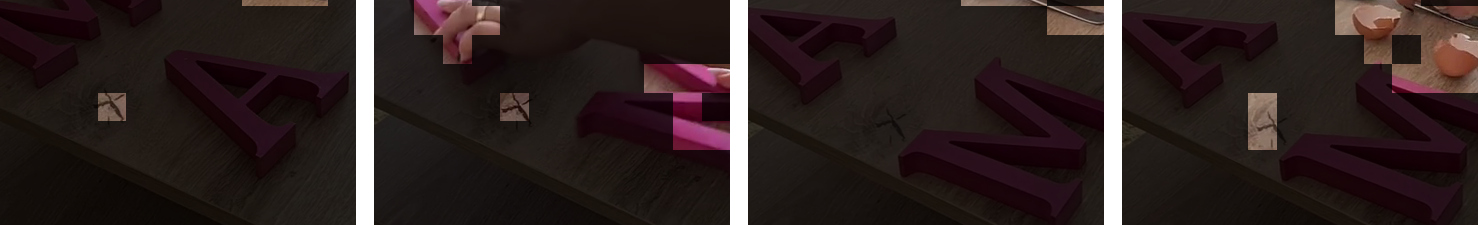} & \raisebox{0.032\columnwidth}[0pt][0pt]{(a)} \\
\modelT{} \incorrect{} \CharOrderAccuracyT{}\% & \includegraphics[width=\linewidth]{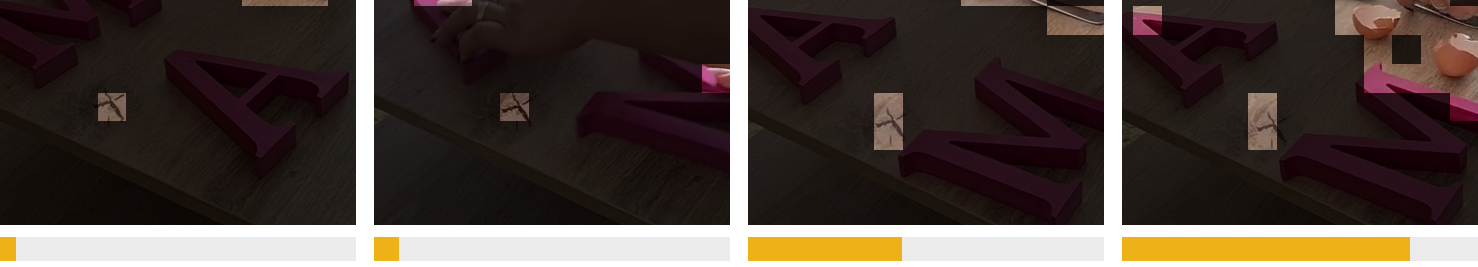} & \\
\modelP{} \correct{} \CharOrderAccuracyP{}\% & \includegraphics[width=\linewidth]{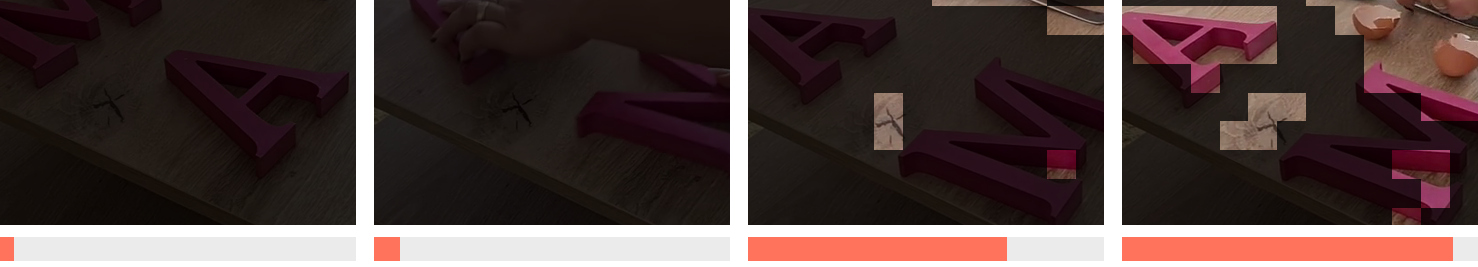} & \\
\noalign{\vskip-\arrayrulewidth}
\cline{3-3}
\noalign{\vskip\arrayrulewidth\vspace{3pt}}
\modelS{}, $k{=}\CharOrderShownS{}$ & \includegraphics[width=\linewidth]{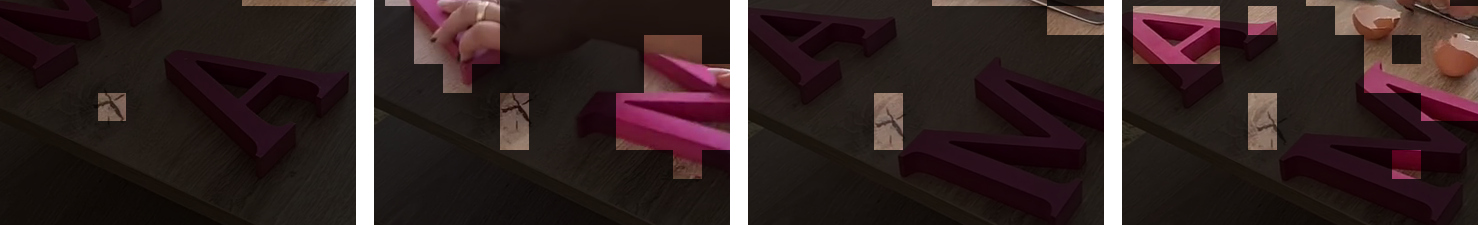} & \raisebox{0.032\columnwidth}[0pt][0pt]{(b)} \\
\modelT{}, $k{=}\CharOrderShownT{}$ & \includegraphics[width=\linewidth]{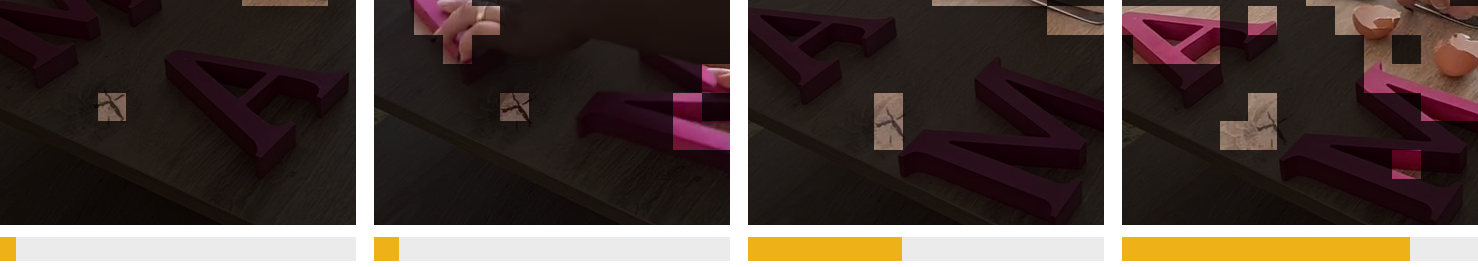} & \\
\noalign{\vskip-\arrayrulewidth}
\cline{3-3}
\noalign{\vskip\arrayrulewidth}
\end{tabular}
\arrayrulecolor{black}
\caption{%
What each model keeps for the MVBench question ``What is the order of the letters at the end?'' The answer is \texttt{AM}.
Kept patches are in color, pruned patches dimmed, and the bar under a frame shows its temporal probability.
Frame labels give the sampled frame number and total sampled frame count.
(a) Accuracy for all three models at $k=\CharOrderK{}$, measured over \CharOrderDraws{} answers sampled at temperature \CharOrderTemperature{}.
This is the smallest tested $k$ at which \modelP{} gets all \CharOrderDraws{} correct.
(b) \modelS{} and \modelT{}, each at its smallest tested $k$ with all \CharOrderDraws{} sampled answers correct.}
\label{fig:qualitative}
\end{figure}

\Cref{fig:qualitative} shows an MVBench question about the end of a video~\cite{li2024mvbench}.
The answer is visible
at the end,
after the letters swap from \texttt{MA} to \texttt{AM}.
Every frame in the figure shows the letters, so all of them hold spatially relevant patches.
The figure crops the frames around the letters.
At $k=\CharOrderK{}$,
\modelS{} cannot differentiate the ending from the rest of the video and keeps only \CharOrderLateS{}\% of its patches in the ending half.
While \modelT{} gives the opening half a mean temporal probability of \CharOrderTemporalEarlyT{} (against \CharOrderTemporalLateT{} for the ending half), the spatial probabilities of some patches around the letters keep them above the cutoff, so it still spends \CharOrderEarlyT{}\% of its kept patches
in the opening half.
Both answer \texttt{MA}
in all \CharOrderDraws{} samples, and they first answer all samples correctly at $k=\CharOrderShownS{}$ and $k=\CharOrderShownT{}$, respectively.
\modelP{} keeps \CharOrderLateP{}\% of its patches in the ending half
and answers correctly in all \CharOrderDraws{} samples at $k=\CharOrderK{}$.

None of the HLVid questions refers to a part of the video or to a relation between events,
and the temporal head correctly gives almost every frame a high probability in both stages (median \InfHLVTemporal{}),
so the gain of \modelP{} on HLVid comes from the recalibrated spatial head.

\section{Conclusion}
\label{sec:conclusion}
We presented \method{},
a patch pruner that decides which patches of a video a question needs from their spatial and temporal relevance,
before the vision encoder of the target model.
The spatial module learns which patches are relevant to the question from segmentation masks with prompt templates.
The temporal module learns which frames are relevant to the question from temporal windows distilled from a reasoning model,
including frames
that are visually irrelevant to the question.
Preference fine-tuning teaches them to balance their influence using the smallest tested masks that let the target model answer correctly.
On four video QA benchmarks with Qwen3.5-9B,
\method{} matches the accuracy of Vista-LLM and AutoGaze with up to \PriorMatchSpeedHi{}$\times$ lower post-upload TTFT,
and it improves accuracy by up to \VistaLatGainHi{} points over Vista-LLM at matched TTFT.

\para{Limitations and future work.}
\method{} keeps its spatial and temporal paths apart,
as the temporal module does not feed its features back to the patch tokens,
and stage 3 searches the two labels separately.
Letting the spatial module attend to the temporal states
and searching both labels jointly may help them better decide together.
Stage 3 learns only from the masks
its search tries,
and reinforcement learning could
let the pruner explore beyond the known working masks.
Finally,
our design focuses on patch, frame, and temporal representations.
We have not explored richer ways to extract the question's meaning,
which could help identify relevant patches and frames on complex questions.

{
    \small
    \bibliographystyle{ieeenat_fullname}
    \bibliography{references}
}

\ifappendix
\clearpage
\appendix
\unless\ifdefined\arxivversion
  \maketitlesupplementary
\fi
\section{Prompt templates for spatial pretraining}
\label{supp:templates}

Stage 1 of training (\cref{sec:stage1}) turns a set of one or two classes into a question with one of the templates in \cref{tab:templates}.
\texttt{\{target\}} is the class names with ``the'', in plural form for countable classes, joined by ``and'' when there are two classes (\eg, ``the dogs and the grass'').
\texttt{\{plural\_target\}} is the plural class names joined by ``and''.
\texttt{\{verb\_be\}} is ``are'' when there are two classes or when every class is countable, and ``is'' otherwise.
Count templates are used only when every class in the set is countable.

\begin{table}[h]
\centering
\small
\begin{tabular}{@{}ll@{}}
\toprule
Type & Template \\
\midrule
Locate & Locate \{target\} in the image. \\
& Locate \{target\} in this image. \\
& Find \{target\} in the image. \\
& Where \{verb\_be\} \{target\} in the image? \\
& Where \{verb\_be\} \{target\}? \\
& Show me \{target\} in the image. \\
& Point out \{target\}. \\
& Locate \{plural\_target\} in the image. \\
\midrule
Count & How many \{plural\_target\} are in this image? \\
& How many \{plural\_target\} are in the image? \\
& Count the number of \{plural\_target\}. \\
& Count the \{plural\_target\} in the image. \\
& Count all \{plural\_target\} in this image. \\
& What is the total count of \{plural\_target\}? \\
& How many \{plural\_target\} can you see? \\
& How many \{plural\_target\} are there in the image? \\
\bottomrule
\end{tabular}
\caption{The 16 prompt templates for spatial pretraining.}
\label{tab:templates}
\end{table}

\section{Training details}
\label{supp:training}

\Cref{tab:hyperparams} lists the training hyperparameters of the 3 stages.
\begin{table}[t]
\centering
\footnotesize
\setlength{\tabcolsep}{3pt}
\begin{tabular}{@{}lccc@{}}
\toprule
& Stage 1 & Stage 2 & Stage 3 \\
\midrule
Trained parts & Q-Former, head & temporal path & both paths \\
Learning rate & 7.5e-5 & 1e-5 & 5e-7 (s), 1e-6 (t) \\
LR decay & cosine & linear & linear \\
Warmup & 5\% & 10\% & 10\% \\
Max.\ epochs & 20 & 5 & 5 \\
Epochs run (selected) & 16 (13) & 5 (4) & 5 (4) \\
Selected by & val.\ patch AP & val.\ $\mathcal{L}^{\mathrm{t}}$ & val.\ $\mathcal{L}$ \\
Batch size & 256 & 48 & 48 \\
GPUs & 16 & 24 & 24 \\
Weight decay & 0.01 & 0.01 & 0.01 \\
Gradient clip & 1 & 1 & 1 \\
\bottomrule
\end{tabular}

\caption{Training hyperparameters of the three stages.
All stages use AdamW, with no weight decay on queries, normalization parameters, and biases, and BF16.
Stage 1 stops early on the validation patch AP,
and stage 3 sets separate learning rates for the spatial (s) and the temporal (t) path.
Each stage keeps the epoch with the best validation score.}
\label{tab:hyperparams}
\end{table}

\subsection{Temporal labels of stage 2}
\label{supp:stage2}

This section details the distillation of the temporal labels of stage 2 (\cref{sec:stage2}).

The distillation pipeline has four steps,
and a question is discarded at the first step it fails.

\para{1.\ Question type.}
\teachermodel{} reads the question text, without the video,
and sorts the question into one of five types:
a timestamp (\eg, ``at 1:20''),
a segment of the video (\eg, ``at the end''),
a relation between events (\eg, ``after X''),
temporal-related question (\eg, ``how long''),
or a non-temporal question.
Only the first three types point to a specific moment of the video;
we call them \emph{temporal} questions,
and only these questions enter the pipeline.
The other questions are \emph{replay} questions.
All their frames are considered relevant, $y^{\mathrm{t}}_f = 1$,
which keeps the pruner from dropping frames when the question does not point to a moment.

\para{2.\ Teacher checks.}
\teachermodel{} answers the question 3 times from the full video
and 3 times from the question text alone,
each answer independently.
We discard the question if any of the full-video answers is wrong,
because a teacher that cannot answer the question cannot tell where its evidence is.
We also discard it if all 3 text-only answers are right,
because then a correct answer can be derived from the text alone.

\para{3.\ Window proposal.}
\teachermodel{} watches the full video and proposes $W$,
which may contain several disjoint windows,
without answering the question.
We ask \teachermodel{} to be conservative,
so it leaves out only the footage that the question clearly rules out,
and keeps the rest when in doubt.
For a question about the beginning or the end,
$W$ is that half of the video;
after an event,
from the event to the end of the video;
before an event,
from the beginning through the event;
and $W$ always includes an event that the question refers to.
There is no limit on the number or the length of the windows.
A timestamp may refer to the position in the video file
or to a clock shown in the frames, such as a match clock,
so for a timestamp question \teachermodel{} proposes windows for both readings, in file time,
and says which reading the question means;
we discard the question if \teachermodel{} cannot tell.

\para{4.\ Verification.}
We black out every frame outside $W$,
keeping the duration and the timing of the video,
and \teachermodel{} answers 3 times from this masked video.
$W$ is accepted if all 3 answers are correct.
Otherwise,
\teachermodel{} sees its earlier windows and their results, but not the correct answer,
and proposes new windows.
We discard the question after 3 rejected proposals.

\teachermodel{} answers the checks of step 2 and proposes windows with maximum reasoning effort,
and it answers the verification of step 4 with minimal effort,
so that a correct answer comes from the visual evidence in $W$
rather than from reasoning about what the rest of the video likely shows.

\para{Dataset.}
We distill all \TrainLLaVAQN{} temporal multiple-choice questions of LLaVA-Video-178K~\cite{zhang2025llavavideo}.
Its videos are at most \TrainLLaVAMaxMin{} minutes long,
much shorter than the videos the pruner sees at inference,
so we add questions from VideoMarathon~\cite{lin2025videomarathon},
whose videos run up to \TrainVMMaxMin{} minutes.
From VideoMarathon,
we take only the multiple-choice temporal-perception questions,
and we sample \TrainVMQN{} of them, longest videos first.
Of the \TrainQN{} questions that reach step 2,
\TrainAcceptedN{} get verified windows
(\TrainAcceptedLLaVAN{} from LLaVA-Video-178K and \TrainAcceptedVMN{} from VideoMarathon).
Step 2 discards \TrainDroppedN{} questions that \teachermodel{} answers wrongly from the full video
and \TrainSkippedN{} that it answers correctly from the question text alone.
Step 3 discards \TrainAmbiguousN{} timestamp questions for which \teachermodel{} cannot tell whether the timestamp means video file time or a clock shown in the frames.
Step 4 discards \TrainRejectedN{}.
We remove every video that also appears in an evaluation benchmark
and split the rest into training and validation sets by video,
so that no video appears in both.
Together with the replay questions,
the training set has \TempTrainN{} questions and the validation set has \TempValN{}%
.
The verified windows cover a median \LabelCovLLaVA{}\% of a LLaVA-Video-178K video
but only \LabelCovVM{}\% of a VideoMarathon video (\cref{fig:label_coverage}),
as the VideoMarathon videos are much longer
(a median of \LabelDurVM{} minutes against \LabelDurLLaVA{} seconds).
For \LabelHalfPct{}\% of the questions, the windows cover exactly half the video.
Most of these questions ask about the beginning or the end of the video,
for which \teachermodel{} conservatively marks the half of the video that the question refers to.

\begin{figure}[t]
\centering
\includegraphics[width=\linewidth]{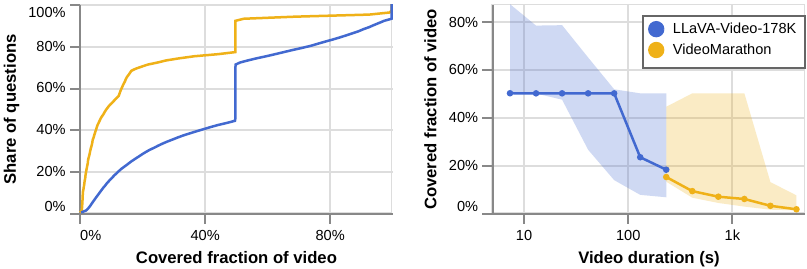}
\caption{Fraction of each training video inside its verified windows.
Left, the distribution over questions.
Right, the median and the interquartile range by video duration.}
\label{fig:label_coverage}
\end{figure}

\subsection{Training of stage 3}
\label{supp:stage3}

This section details the training of stage 3 (\cref{sec:stage3}).

\para{Spatial labels.}
Let $c(k) = \mathrm{true}$ if and only if the target model answers correctly from the patches kept at ratio $k$.
Although a larger $k$ makes a correct answer more likely, $c(k)$ is not monotonic in $k$,
and a correct answer at a single small $k$ may be a lucky guess.
To make the spatial labels of \cref{sec:stage3} more robust to this noise,
we
take the smallest $k$ whose next larger value in $\mathcal{K}$ also gives a correct answer,
\begin{align*}
k^{\star} = \min \{\, k_i : i < |\mathcal{K}|,\; c(k_i) \text{ and } c(k_{i+1}) \,\}.
\end{align*}
The patches kept at $k^{\star}$ are relevant, $y^{\mathrm{s}}_{f,p} = 1$,
and all other patches are not, $y^{\mathrm{s}}_{f,p} = 0$.

\para{Offline search.}
The search for $\delta^\star$ stops at the first $\delta$ that gives a correct answer,
and the search for $k^\star$ answers once at each ratio in $\mathcal{K}$.
Both searches run offline,
and their labels are stored once,
so training needs no call to the target model.

\para{Dataset.}
We use the same training and validation splits as stage 2 (\cref{sec:stage2}),
which hold the temporal questions with verified windows
and the replay questions.
A question is kept only if it receives both labels;
\PrefTrainN{} training and \PrefValN{} validation questions remain%
.

\para{Training.}
The spatial scorer head is trained on the new spatial labels
with the
binary cross-entropy $\mathcal{L}^{\mathrm{s}}$ of stage 1,
and the temporal scorer head is trained on the new temporal labels
with $\mathcal{L}^{\mathrm{t}}$ of stage 2.
We recompute both positive weights on the kept training questions,
$w^{\mathrm{s}}_{\scriptscriptstyle +} = \PrefSpatialPosW{}$ and $w^{\mathrm{t}}_{\scriptscriptstyle +} = \PrefTemporalPosW{}$,
and average the two losses,
\begin{align*}
\mathcal{L} = \tfrac12 \big(\mathcal{L}^{\mathrm{s}} + \mathcal{L}^{\mathrm{t}}\big).
\end{align*}
Because both modules now train,
we stop the gradient where the temporal module reads the patch tokens,
so the frame pooling of \cref{sec:temporal} becomes
\begin{align*}
u_{l,f} = \tfrac{1}{P} \textstyle\sum_{p} \mathrm{sg}\big(P^{\times}_{l,f,p}\big),
\end{align*}
where $\mathrm{sg}(\cdot)$ passes its input unchanged and blocks its gradient.
Only the spatial loss updates the spatial-relevance module,
and only the temporal loss updates the temporal-relevance module.

\section{Implementation details}
\label{supp:implementation}

\subsection{Pruning before the vision encoder}
\label{supp:preencoder}
The vision encoder takes a large part of the runtime.
On HLVid, whose frames are large,
the dense model spends \QwenEncHLV{}s of its \QwenTTFTHLV{}s time to first token in the vision encoder
(\QwenEncVMME{}s of \QwenTTFTVMME{}s on VideoMME).
Pruning after the encoder only shortens the LLM prefill,
so the runtime cannot drop below the encoder cost.
With post-encoder pruning at \(k=\FixK{}\), the encoder's share of TTFT rises to an estimated \PostEncVitPctLo{}--\PostEncVitPctHi{}\% on MVBench, VideoMME, and LongVideoBench, before accounting for pruning overhead.
Vista-LLM shows this limit,
as its encoder and scout stage takes \StageVistaLoVMME{}--\StageVistaHiVMME{}s on VideoMME at every keep ratio.
Pruning before the encoder removes both costs,
and at $k=10\%$ the whole time to first token of \method{} is lower than the encoder stage of the dense model alone (\cref{sec:results:speed}).

\subsection{Low-resolution thumbnail}
\label{supp:thumbnail_design}
While pruning before the encoder reduces vision encoder time, it also has a drawback.
Pruned patches never pass through the encoder,
so their information cannot be merged into the kept tokens afterwards,
as post-encoder methods such as Vista-LLM do \cite{li2026vista}.
To give the target model context from the pruned regions at low cost,
we downsample each frame by $8\times$ per side and always keep its tokens,
which cost \CoarseCellPct{}\% of the full-resolution tokens.
This thumbnail shows the target model the rest of the scene,
such as the layout, the background, and the objects outside the kept patches%
.

\subsection{Reusing the query--text path}
In every Q-Former layer,
the query--text path does not read the patches,
so we run it once per question and reuse its outputs for all frames.

\subsection{Selecting and packing video tokens}
\label{supp:video_packing}

\para{Qwen's patch geometry.}
Qwen's patch embedding spans two consecutive sampled frames, and its vision encoder merges each \(\MergeSide{}\times\MergeSide{}\) block of spatial patches into one visual token.
One location on \method{}'s scoring grid therefore controls an entire $\MergeSide{}\times\MergeSide{}$ spatial block of Qwen patches.
We average the spatial logits at each location across the two frames and average the temporal logits over the same frames.
We apply the sigmoid to each average and multiply the resulting probabilities to score the block of \(\MergeSide{}\times\MergeSide{}\) spatial patches across the two frames.

\para{Selecting blocks.}
At a fixed keep ratio \(k\), we rank the blocks across the whole video and select the highest-scoring \(\lceil kN\rceil\), where \(N\) is the number of blocks before pruning.
Thumbnail tokens are added on top of this count.

\para{Running the vision encoder.}
We gather the selected blocks before patch embedding and retain their original spatial coordinates for the encoder's position embeddings.
The encoder attends over the retained patches within each two-frame group, and its usual spatial merger turns each block into one visual token.
We encode the thumbnail separately with the same encoder and merger.

\para{Building the language model's input.}
For each two-frame group, we put the thumbnail tokens before the retained full-resolution tokens and replace the corresponding visual placeholders in Qwen's input.
The timestamp text and video delimiters stay in place.
Retained full-resolution tokens use their original spatial coordinates for MRoPE.
For each thumbnail token, we use the coordinates of the full-resolution grid cell that contains the center of the region it covers.
The position offset for the next frame group still advances by the original grid's larger dimension, so pruning shortens the input sequence while preserving the position spacing between groups.

\section{Additional results}
\label{supp:results}

\subsection{Why the temporal term of the stage-2 model rarely acts}
\label{supp:skew}
The keep probability of a patch is the product of its spatial probability and the temporal probability of its frame (\cref{sec:overview}),
and the pruner keeps the $\lceil k N \rceil$ patches with the highest keep probabilities (\cref{sec:setup}).
A patch with a spatial probability near one on an irrelevant frame,
scaled down by a low temporal probability,
still outranks a patch with a spatial probability far below \InfLow{} on a relevant frame,
even when scaled by a high temporal probability.
The pruner therefore still keeps the spatially relevant patches of temporally irrelevant frames.

\subsection{TTFT breakdown}
\label{supp:breakdown}

\begin{figure}[tp]
\centering
\includegraphics[width=\linewidth]{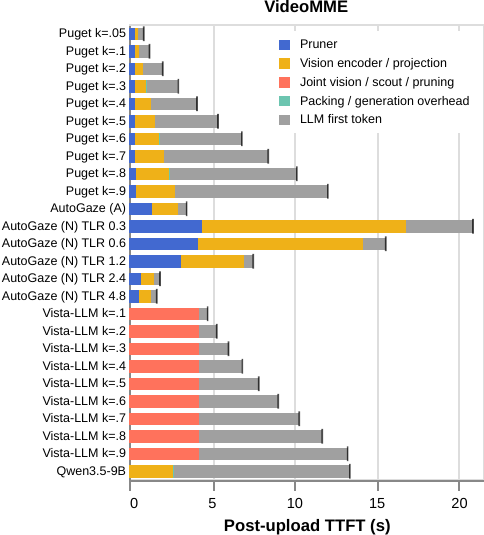}
\caption{TTFT breakdown on VideoMME for every operating point in \cref{fig:frontier}. Each stack sums to post-upload TTFT (black tick).}
\label{fig:breakdown}
\end{figure}
\begin{figure}[tp]
\centering
\includegraphics[width=\linewidth]{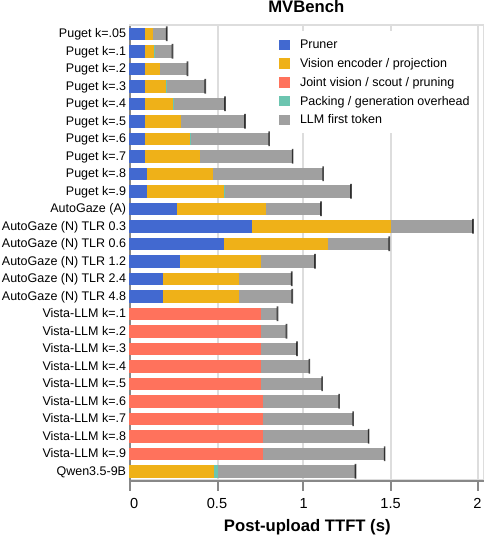}
\caption{TTFT breakdown on MVBench.}
\label{fig:breakdown_mvb}
\end{figure}
\begin{figure}[tp]
\centering
\includegraphics[width=\linewidth]{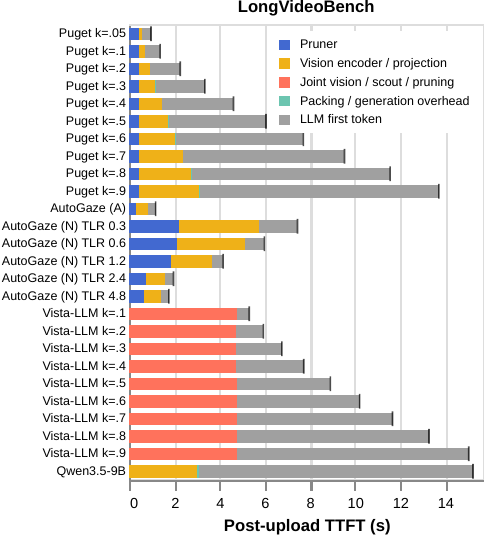}
\caption{TTFT breakdown on LongVideoBench.}
\label{fig:breakdown_lvb}
\end{figure}
\begin{figure}[tp]
\centering
\includegraphics[width=\linewidth]{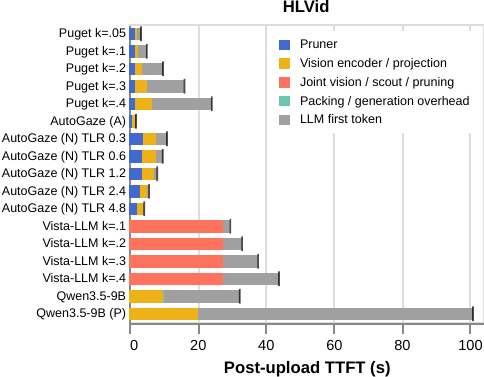}
\caption{TTFT breakdown on HLVid. Qwen3.5-9B~(P) projects the unpruned target model on all HLVid frames at \SampleFPS{}~FPS.}
\label{fig:breakdown_hlv}
\end{figure}

\Cref{fig:breakdown,fig:breakdown_mvb,fig:breakdown_lvb,fig:breakdown_hlv} split the post-upload TTFT of every operating point of \cref{fig:frontier} into its stages (\cref{sec:results:speed}).
Without pruning, the LLM prefill dominates TTFT.
On VideoMME, the unpruned target model spends \BdQwenPrefillVMME{}~s of its \QwenTTFTVMME{}~s in prefill
and \BdQwenVisVMME{}~s in the vision encoder.
On HLVid, the unpruned target model keeps only \BdQwenHLVKeptPct{}\% of the frames to fit its context.
Qwen3.5-9B~(P) projects its TTFT as if it were to run on all frames.
The projection scales the vision encoder time by the number of frames, as each frame is encoded at the same resolution,
and extrapolates prefill with a fit of $a n + b n^2$ to the prefill times of \method{} and Vista-LLM at $n$ input tokens.

\method{} prunes before the vision encoder, so it reduces both the vision encoder and the prefill time, and both shrink with $k$.
On VideoMME, the vision encoder takes \BdPugetVisVMMELo{}~s at $k = \SweepKLow{}$ and \BdPugetVisVMMEHi{}~s at $k = \SweepKTo{}$,
and prefill takes \BdPugetPrefillVMMELo{}~s and \BdPugetPrefillVMMEHi{}~s.
The pruner itself costs nearly the same at every $k$,
from \BdPrunerMVB{}~s on MVBench to \BdPrunerHLV{}~s on HLVid,
because it scores every patch of every frame in one pass, and the number of frames does not depend on $k$.

Vista-LLM prunes after the vision encoder, so it reduces only the prefill time.
Its vision encoder still encodes every patch,
so its combined vision, scout, and pruning time is the same at every $k$,
from \BdVistaFloorMVB{}~s on MVBench to \BdVistaFloorHLV{}~s on HLVid,
and it takes at least \BdVistaFloorShare{}\% of TTFT at $k = \BdVistaKLow{}$.
On every benchmark, this fixed cost alone exceeds the whole TTFT of \method{} up to $k = \BdVistaFloorK{}$.

AutoGaze also prunes before its vision encoder.
Unlike the pruner of \method{}, its gaze model decodes its gazing decisions one at a time, even in a batch,
so its gazing time grows with the number of patches it gazes at.
On the same videos, lowering the TLR from \AutoGazeTHigh{} to \AutoGazeTLow{} makes gazing \BdAGGazeDropLo{}--\BdAGGazeDropHi{}$\times$ slower.
Its gaze model also runs on every tile of every frame,
so gazing and the vision encoder take at least \BdAGGazeVisMin{}\% of its TTFT at every setting.

\subsection{Effect of the low-resolution thumbnail}
\label{supp:thumbnail}

\begin{figure}[tp]
\centering
\includegraphics[width=\linewidth]{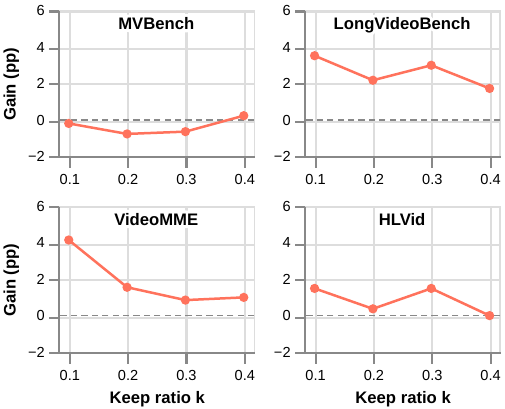}
\caption{Accuracy gain of \method{} with the thumbnail over \method{} without the thumbnail (dashed line).%
}
\label{fig:supp_thumbnail_gains}
\end{figure}
\newcommand{\ThumbnailKeepRatios}{.10,.20,.30,.40}
\newcommand{\ThumbnailConfidence}{95}
\newcommand{\ThumbnailBootstrapDraws}{20{,}000}
\newcommand{\ThumbnailMixed}{148}
\newcommand{\ThumbnailCoarseOnly}{988}
\newcommand{\ThumbnailFineOnly}{832}
\newcommand{\ThumbnailLocalGain}{64}
\newcommand{\ThumbnailCountLoss}{28}
\newcommand{\ThumbnailOtherLoss}{92}
\newcommand{\ThumbnailTemporalGain}{1}
\newcommand{\ThumbnailTemporalPairs}{4{,}592}
\newcommand{\ThumbnailControlK}{.20}
\newcommand{\ThumbnailCountCoarse}{49.0}
\newcommand{\ThumbnailCountFine}{57.5}
\newcommand{\ThumbnailLocalCoarse}{49.0}
\newcommand{\ThumbnailLocalFine}{39.5}
\newcommand{\ThumbnailJainBinWidth}{0.1}
\newcommand{\ThumbnailMinBinPairs}{100}
\newcommand{\ThumbnailJainTopBin}{0.9--1.0}
\newcommand{\ThumbnailMVHighEvenShare}{72.6}
\newcommand{\ThumbnailMVHighEvenLoss}{100}
\newcommand{\ThumbnailMVRestGain}{44}
\newcommand{\ThumbnailMVOverallLoss}{0.35}
\newcommand{\ThumbnailVideoMMEShort}{2.08}
\newcommand{\ThumbnailVideoMMEMedium}{2.58}
\newcommand{\ThumbnailVideoMMELong}{1.00}
\newcommand{\ThumbnailVideoMMEDurationLo}{-2.73}
\newcommand{\ThumbnailVideoMMEDurationHi}{0.54}

We evaluate whether the thumbnail (\cref{supp:thumbnail_design}) improves accuracy at a fixed visual token budget.
For each question and per-sample keep ratio \(k \in \{\ThumbnailKeepRatios\}\),
we run \method{} pruning
with the coarse thumbnail (C) and with fine patches only (F), using the same number of visual tokens in both variants.
Both variants use the same checkpoint and joint scoring rule. \Cref{fig:supp_thumbnail_gains} shows the accuracy gain at each budget.

\begin{figure}[t]
\centering
\includegraphics[width=\linewidth]{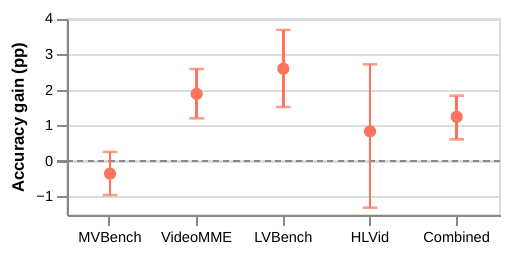}
\caption{Accuracy gain from the thumbnail averaged over the four matched token budgets. Error bars show \ThumbnailConfidence{}\% percentile confidence intervals from a paired cluster bootstrap.
We resample videos with replacement within each benchmark \ThumbnailBootstrapDraws{} times and recompute the gain each time.
The combined gain weights the benchmarks equally.}
\label{fig:supp_thumbnail_average_gains}
\end{figure}

\Cref{fig:supp_thumbnail_average_gains} shows that the thumbnail improves accuracy on VideoMME and LongVideoBench and raises the weighted mean across benchmarks (combined).
The estimated gain is positive on HLVid and slightly negative on MVBench.
Both confidence intervals include zero, so the direction of the effect is uncertain on these benchmarks.
HLVid has only \NHLV{} questions and the fewest source videos, which may contribute to its wider interval.

\para{The thumbnail tends to help more with uneven pruning.}
Temporal pruning can concentrate patches in frames it scores as relevant to the question, leaving some frames with no patches.
Qwen normally receives visual tokens from every sampled frame in an unpruned video.
The thumbnail gives Qwen a coarse view of every sampled frame using part of the same token budget.
We test whether the thumbnail's extra coverage improves accuracy more when F distributes its patches unevenly across frames.

We reconstruct F's patch allocation from the released scores and matched
token counts. We measure how evenly F distributes its patches across frames
using Jain's fairness index~\cite{jain1984fairness}. For a clip with
\(T\) frames, let \(n_i\) be the number of patches retained in frame
\(i\). Evenness is
\[
\mathrm{Evenness} = \frac{\Big(\sum_{i=1}^{T} n_i\Big)^2}
         {T\sum_{i=1}^{T}n_i^2}.
\]
Evenness is one when every frame receives the same number of patches
and decreases as patches concentrate in fewer frames.
For each benchmark, we group evenness scores from all four token budgets into bins of width \ThumbnailJainBinWidth{}
(\cref{fig:supp_thumbnail_jain}). \Cref{fig:supp_thumbnail_coverage}
shows C's accuracy gain over F for each bin with more than \ThumbnailMinBinPairs{} question--budget pairs.
C's gain over F generally falls as coverage becomes more even on VideoMME and LongVideoBench.
HLVid has too few bins above the sample cutoff to establish a trend.

\begin{figure}[t]
\centering
\includegraphics[width=\linewidth]{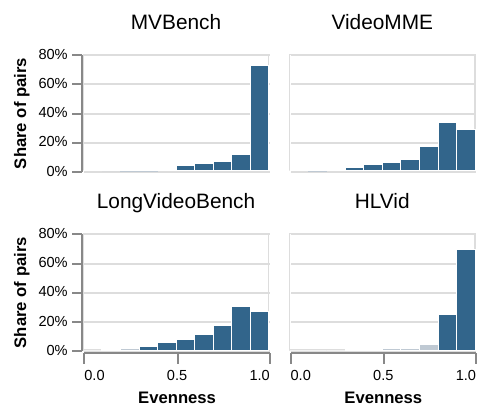}
\caption{Distribution of evenness for F across the four matched token budgets.
Gray bars mark bins with \ThumbnailMinBinPairs{} or fewer question--budget pairs.}
\label{fig:supp_thumbnail_jain}
\end{figure}

\begin{figure}[t]
\centering
\includegraphics[width=\linewidth]{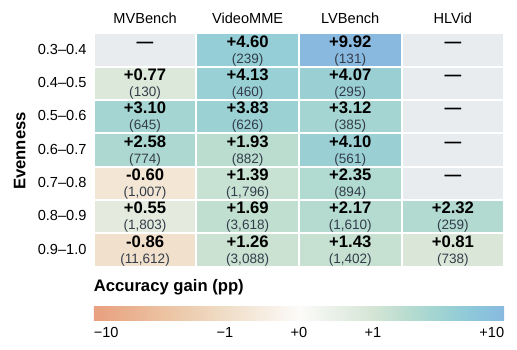}
\caption{Accuracy gain of C over F in percentage points by evenness bin.
Blue indicates gains and orange indicates losses. Parentheses give the number of question--budget pairs.
Gray cells are bins with \ThumbnailMinBinPairs{} or fewer pairs.}
\label{fig:supp_thumbnail_coverage}
\end{figure}

\para{Why MVBench is nearly tied.}
MVBench has the largest share of question--budget pairs in the highest evenness bin
(\ThumbnailJainTopBin{}), at \ThumbnailMVHighEvenShare{}\%.
C gets \ThumbnailMVHighEvenLoss{} fewer answers correct in that bin and \ThumbnailMVRestGain{} more
across the remaining bins, yielding an overall loss of \ThumbnailMVOverallLoss{} percentage points.
This pattern is consistent with the thumbnail adding little temporal coverage when F already spreads patches across the clip.

\subsection{Comparison with Vista-LLM Scout}
\label{supp:scout}
\newcommand{\ScoutPoints}{16}
\newcommand{\ScoutFrontierPoints}{15}
\newcommand{\ScoutFasterMatches}{15}
\newcommand{\ScoutMoreAccurateMatches}{14}
\newcommand{\ScoutUnmatchedK}{0.4}
\newcommand{\ScoutSpeedMin}{1.03}
\newcommand{\ScoutSpeedMax}{5.63}
\newcommand{\ScoutGainMin}{0.93}
\newcommand{\ScoutGainMax}{18.66}
\newcommand{\ScoutTieK}{0.4}
\newcommand{\ScoutTieSpeedup}{1.25}
\newcommand{\ScoutVideoMMEGain}{-0.09}
\newcommand{\ScoutVideoMMELo}{-0.85}
\newcommand{\ScoutVideoMMEHi}{+0.67}
\newcommand{\ScoutConfidence}{95}
\newcommand{\ScoutDraws}{20,000}

To isolate the effect of the patch scorer, we replace \method{}'s scorer with Vista-LLM's Semantic Scout~\cite{li2026vista} in the same pipeline, which prunes patches before the vision encoder in both cases.
Both scorers see the full question and answer choices.
We use keep ratios \(k \in \{\ThumbnailKeepRatios{}\}\), where \(k\) is the fraction of patches retained from each video before adding the thumbnail.
The two runs use the same frame sampling, coarse thumbnail, and Qwen target model.

\begin{figure}[t]
\centering
\includegraphics[width=\linewidth]{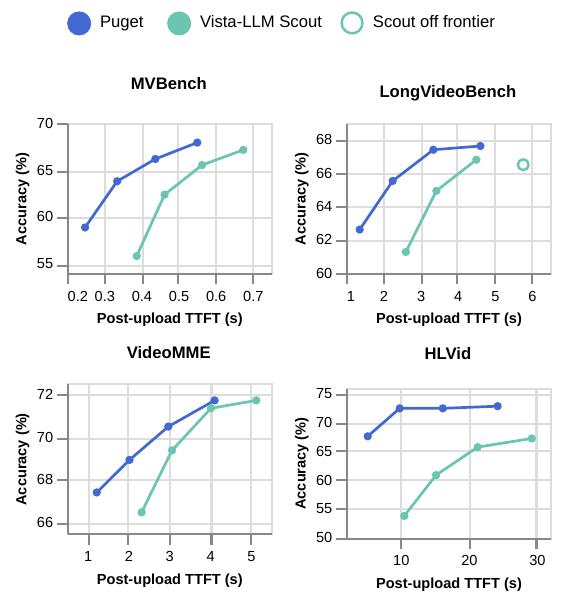}
\caption{Accuracy versus mean TTFT for \method{} and Vista-LLM Scout.
Hollow markers indicate Scout settings outside its Pareto frontier.
TTFT covers scoring, pruning, and Qwen through the first token, and excludes video decoding,
host preprocessing, and the transfer of video data to the GPU.}
\label{fig:supp_scout_ttft}
\end{figure}

\para{Accuracy versus TTFT.}
We compare all \ScoutPoints{} measured \method{} settings with the \ScoutFrontierPoints{} settings on Scout's Pareto frontiers, matching within each benchmark (\cref{fig:supp_scout_ttft}).
For each \method{} point, we select the slowest Scout point with equal or lower accuracy.
Scout takes \ScoutSpeedMin{}--\ScoutSpeedMax{} times as long in \ScoutFasterMatches{} comparisons.
On LongVideoBench at \(k=\ScoutUnmatchedK{}\), the only Scout setting that \method{} improves on in both accuracy and TTFT lies off Scout's Pareto frontier.
We also select the least accurate Scout point with equal or higher TTFT.
This rule also leaves the LongVideoBench setting at \(k=\ScoutUnmatchedK{}\) without an eligible match.
\method{} is \ScoutGainMin{}--\ScoutGainMax{} percentage points more accurate in \ScoutMoreAccurateMatches{} comparisons.
On VideoMME at \(k=\ScoutTieK{}\), the accuracy is the same but Scout takes \ScoutTieSpeedup{} times as long.
We compare \method{}'s pruner head to head with Vista-LLM's Scout by swapping only the pruner in the same pipeline.
On every benchmark, some \method{} settings have both higher accuracy and lower TTFT than points on Scout's Pareto frontier.

\begin{figure}[t]
\centering
\includegraphics[width=\linewidth]{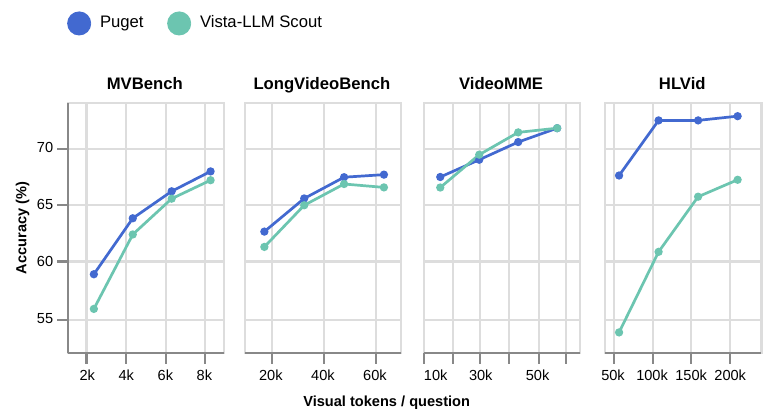}
\caption{Accuracy at matched visual token counts. The two scorers retain the same number of visual
tokens for each question at each keep ratio.}
\label{fig:supp_scout_tokens}
\end{figure}

\para{Accuracy at matched token counts.}
\method{} is more accurate at each of the four budgets on MVBench, LongVideoBench, and HLVid (\cref{fig:supp_scout_tokens}).
On VideoMME, the mean difference across budgets is \ScoutVideoMMEGain{} percentage points
(with \ScoutConfidence{}\% confidence interval [\ScoutVideoMMELo{}, \ScoutVideoMMEHi{}]).
We obtain the confidence interval by resampling source videos with replacement \ScoutDraws{} times,
keeping both methods' answers and all budgets together for each sampled video.

\section{Artifact}
\label{supp:artifact}

The anonymous artifact repository contains the code for data curation, training, and the
model implementation.
It is available at \href{https://anonymous.4open.science/r/cvpr-puget}{anonymous.4open.science/r/cvpr-puget}.

\fi

\end{document}